\documentclass{article}

\usepackage{arxiv}

\usepackage[utf8]{inputenc} 
\usepackage[T1]{fontenc}    
\usepackage{hyperref}       
\usepackage{url}            
\usepackage{booktabs}       
\usepackage{amsfonts}       
\usepackage{nicefrac}       
\usepackage{microtype}      
\usepackage{subcaption}
\usepackage{tabularx}
\usepackage{lipsum}
\usepackage{multirow}
\usepackage{graphicx}
\usepackage[numbers,sort&compress]{natbib}
\graphicspath{ {./images/} }
\usepackage{xcolor}
\usepackage{booktabs}
\usepackage{colortbl}

\usepackage{amsmath,amssymb,amsthm}
\usepackage{natbib}
\hypersetup{hidelinks}
\theoremstyle{definition}
\newtheorem{rjprop}{Proposition}

\definecolor{oursblue}{RGB}{235,243,251}

\definecolor{QuestionBlue}{HTML}{1F4E79}

\newcommand{\researchquestion}[1]{%
    \textcolor{QuestionBlue}{\textbf{\textit{#1}}}%
}

\title{Roll-JEPA: Compressing the World Without Losing Control}

\author{
\parbox[t]{0.99\textwidth}{
\centering
\normalsize\bfseries
Fan Yang\textsuperscript{1}\qquad
Yuting Su\textsuperscript{1}\qquad
Yuncheng You\textsuperscript{1}\qquad
Zesen Gan\textsuperscript{2}
\\[3pt]
Fugui Fan \qquad
Ningyuan Zhao\textsuperscript{1}\qquad
Xiaobo Wang\textsuperscript{3}\qquad
Peiguang Jing\textsuperscript{1,*}
\\[3pt]
\normalfont\small
\textsuperscript{1}Tianjin University
\quad
\textsuperscript{2}The Hong Kong University of Science and Technology
\quad
\textsuperscript{3}Shenzhen University of Advanced Technology
\\[2pt]
}
}

\begin{document}
\pagestyle{plain}

\maketitle
\begin{abstract}

Learning compact representations for robot manipulation requires suppressing task-irrelevant variation while preserving information essential for control.
We introduce Roll-JEPA, a simple and efficient
Joint-Embedding Predictive Architecture for implicit
representation compression.
Roll-JEPA jointly optimizes two complementary objectives.
Future prediction encourages
compactness by suppressing unpredictable variations,
while action supervision preserves control-relevant
information and counteracts representation collapse.
This design enables end-to-end training without separate
target networks or explicit anti-collapse regularization.
Roll-JEPA factorizes future latent prediction into successive updates conditioned on short blocks of expert actions.
We establish conditions under which a constant encoder is suboptimal and bound the fraction of feature variance attributable to appearance changes.
We evaluate Roll-JEPA on five simulation benchmarks and
two real-world tasks.
With 20M parameters at inference, Roll-JEPA achieves
96.7\% success across 40 LIBERO tasks after two hours
of training on one RTX~5090.
It also achieves 64.3\% on DexJoCo and 86.3\%/83.7\%
on RoboTwin~2.0.
On LIBERO, future prediction reduces the effective rank
of the feature covariance by 79\% while improving success
by 4.17 percentage points.
Using only the top 32 of 384 principal components,
the policy succeeds in 113 of 120 trials.
These findings suggest that small robot policies
can achieve competitive performance with compact
representations of the world.

Homepage: \href{https://teee000.github.io/Roll-JEPA/}{https://teee000.github.io/Roll-JEPA/} \quad
Code: \href{https://github.com/teee000/Roll-JEPA/}{https://github.com/teee000/Roll-JEPA}

\end{abstract}

\par\medskip
\noindent\begin{minipage}{\linewidth}
    \captionsetup{type=figure}
    \centering
    \includegraphics[width=0.9\linewidth]
    {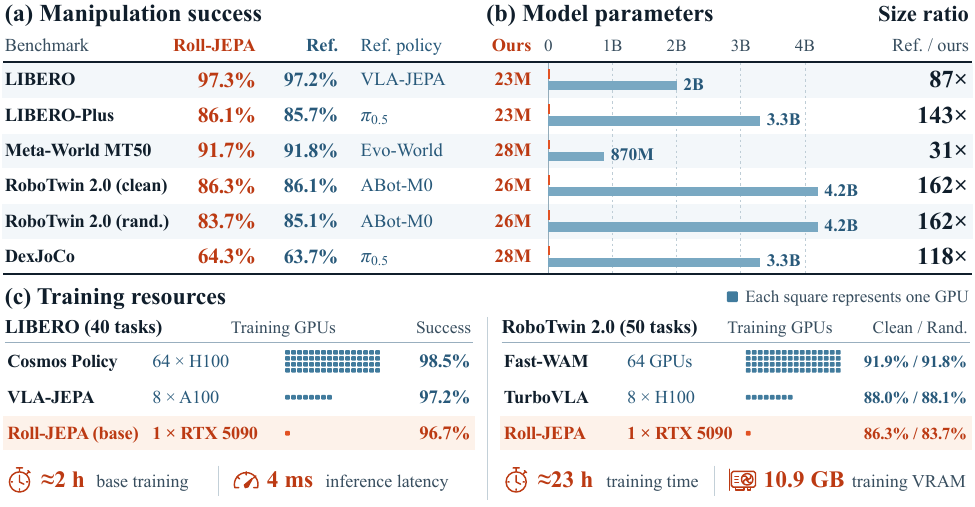}
    \caption{
{Roll-JEPA learns compact representations of the world for efficient robot control.}
    }
    \label{fig:rolljepa_overview}
\end{minipage}
\par

\clearpage
\section{Introduction}

\noindent\emph{A robot may generalize better with a more compact
representation of the world. The challenge is learning what to leave out.}
Scaling up robot policies can improve generalization in manipulation
tasks~\citep{zhu2024scaling}, but parameter count alone tells us
little about which cues a policy uses.
Two policies trained by behavioral cloning (BC) can fit the same
demonstrations equally well yet rely on different cues.
Some of these cues may predict expert actions during training
only because of correlations that disappear at
deployment~\citep{dehaan2019causal,recon,resolvingCausalConfusion}.
One promising approach is to reduce redundancy in the
representations learned through BC~\citep{bcIB}.
\researchquestion{Can small robot policies generalize effectively
by learning compact, control-relevant representations?}

Joint-Embedding Predictive Architectures
(JEPAs)~\citep{assran2023ijepa,vjepa,maes2026lewm} offer a way to learn
both \emph{what to predict} and \emph{how to predict it}.
Predicting future observations in pixel space~\citep{gr1}
requires reconstructing visual details that may be irrelevant
to control.
In a JEPA, the encoder defines the latent space in which
predictions are evaluated.
For robot control, a predictor can model how the latent state
evolves under a sequence of actions~\citep{vjepa2}.
When prediction gradients reach both the current and future
embeddings, two mechanisms can reduce prediction error.
The predictor can learn the underlying dynamics, while
the encoder can suppress variations that are difficult to
predict given the current observation and those actions.
We use the term \emph{implicit representation compression}
when the predictive objective concentrates variance in fewer
latent directions without reducing the embedding dimension
or imposing a compression loss.

Predictability and control relevance need not coincide.
A static background can be easy to predict, while a slight
misalignment during insertion can be difficult to anticipate
yet decisive for the next action.
Taken to its extreme, compression can lead to
\emph{representation collapse}.
A constant representation is perfectly predictable yet
provides no information for distinguishing observations
that require different actions.
To mitigate representation collapse, existing JEPA-based
approaches employ frozen target encoders~\citep{clemente2026lajepa},
stop-gradient operations on future
representations~\citep{xu2026jepapolicy},
or exponential moving average (EMA) updates of the
target encoder~\citep{assran2023ijepa}.
Recent advances in end-to-end JEPA training introduce
explicit regularization to constrain the distribution
of learned representations~\citep{maes2026lewm,meng2026jam}.
Recent work on visual pretraining for robotics highlights
the role of action supervision in shaping control-relevant
representations~\citep{sharma2026caip,pi2026pi1}.
In imitation learning, even subtle visual differences
may call for different actions under the same task
and robot state.
Since collapsing such observations into the same embedding
can increase the action prediction error, action supervision
naturally encourages the encoder to preserve these distinctions.
In imitation learning, predicting the future helps the
encoder learn what to discard, while predicting expert
actions helps it learn what to retain.
This raises a fundamental question:
\researchquestion{Can action supervision alone prevent
representation collapse while allowing future prediction
to drive representation compression?}

We introduce \textbf{Roll-JEPA}, an end-to-end JEPA
for robot manipulation.
Its key design is to use the future representation
both as a learnable prediction target and as an input
to the policy.
A shared encoder maps current and future observations
to $z_t$ and $z_{t+h}$.
Conditioned on $z_t$ and the intervening expert actions,
a latent predictor forecasts $z_{t+h}$ through successive
latent updates.
A shared action head predicts the expert action chunk
following each observation from its corresponding embedding.
Gradients from both objectives propagate through the
current and future representations, allowing action
supervision to shape the prediction target itself.
Future prediction encourages implicit representation
compression, while action supervision preserves
control-relevant distinctions and counteracts collapse.
\textbf{Roll-JEPA jointly optimizes the encoder, action
head, and latent predictor with only two objectives,
without requiring a frozen target encoder, stop-gradient
operations, EMA targets, or explicit anti-collapse
regularization.}
We summarize our contributions as follows.

\begin{itemize}

    \item \textbf{End-to-end JEPA for manipulation.}
    We combine action supervision at both time steps with
    \emph{temporally factorized latent prediction}.
    A shared predictor updates the latent state over successive
    blocks of expert actions.
    Only the final prediction is supervised, so the prediction
    horizon can be held fixed while varying the number of updates.

\item \textbf{Implicit compression without loss of control.}
Our findings suggest that future prediction concentrates
control-relevant information in a low-dimensional subspace.
Despite a 79\% reduction in effective rank, manipulation
success improves by 4.17 percentage points on LIBERO.
Even after discarding over 90\% of the principal components,
the policy retains its performance without retraining.

\item \textbf{When does action supervision rule out collapse?}
We characterize when retaining a visual direction lowers the
optimal joint risk and give a sufficient condition under which
a constant encoder is suboptimal. Under assumptions on action
sensitivity and appearance predictability, we also bound the
fraction of feature variance due to changes in appearance at
a fixed physical state.

\item \textbf{Competitive performance with lightweight policies.}
With 23--28M parameters, Roll-JEPA achieves 97.3\%
success on LIBERO and 86.1\% on LIBERO-Plus, alongside
competitive results in bimanual manipulation on RoboTwin~2.0
and dexterous manipulation on DexJoCo.
All policies are trained on a single RTX~5090 GPU.

\end{itemize}

\begin{figure}[t]
    \centering
    \includegraphics[width=\linewidth, trim=0 75 0 0,clip]
    {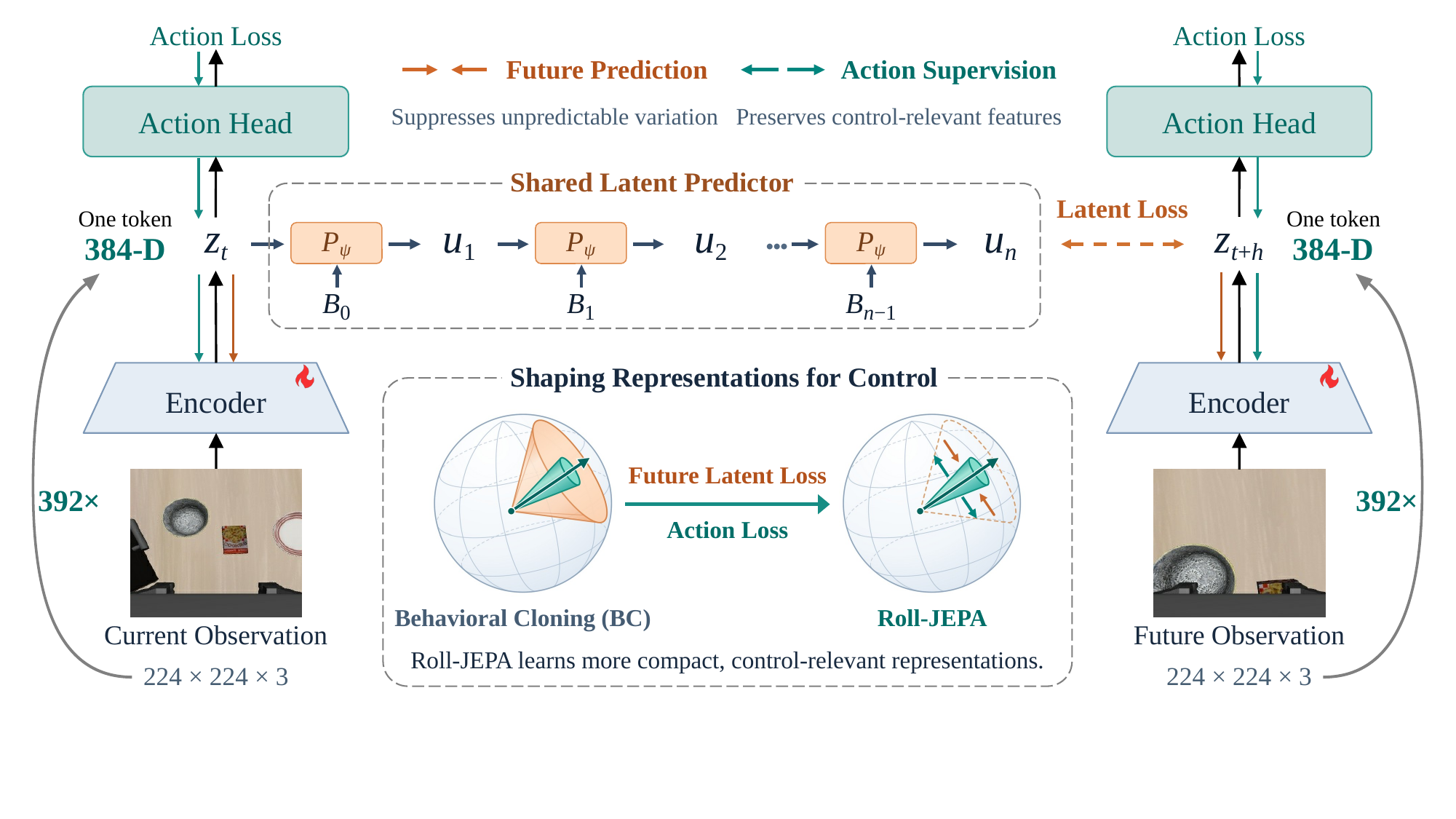}
    \caption{
    \textbf{Overview of Roll-JEPA.}
    A shared encoder maps current and future observations
    into latent representations $z_t$ and $z_{t+h}$.
    A shared action head predicts the corresponding
    expert action chunks from both representations.
    The latent predictor recursively processes
    action blocks to predict the future representation.
    Future latent prediction encourages implicit
    representation compression, while action supervision
    preserves control-relevant information and
    counteracts representation collapse.
    All components are jointly optimized end-to-end
    without explicit anti-collapse regularization.
    }
    \label{fig:roll_jepa_architecture}
\end{figure}

\section{Related Work}
\label{sec:related}

\subsection{Representation Compression in Robot Learning}

Behavioral cloning can exploit visual cues or action
histories that lose predictive value at deployment
~\citep{dehaan2019causal,recon,resolvingCausalConfusion,copycatAgents}.
Reward and transition models help identify which
distinctions matter for control~\citep{dbc,tia}.
Information bottleneck methods limit how much input
information an embedding retains
~\citep{deepVIB,taskDrivenIB,multimodalIB}.
BC-IB applies this principle to imitation learning through
a mutual information penalty~\citep{bcIB}.

MINERVA studies how small a policy can be while maintaining
performance on LIBERO~\citep{minerva}.
RL Token (RLT) compresses the internal representations of
a pretrained vision-language-action model into a single
token to support efficient online reinforcement
learning~\citep{xu2026rlt}.
Roll-JEPA investigates whether compact representations
can emerge implicitly through future latent prediction
at a fixed embedding width.
Drawing on spectral analyses~\citep{rankMe}, we examine
how future prediction concentrates variance in fewer
latent directions and how these directions support
closed-loop control.

\subsection{Visual Representation Learning}

The training objective shapes which aspects of an
observation a visual encoder learns to preserve.
In self-supervised learning, data augmentation provides
a means of specifying desirable invariances.
SimCLR treats augmented views of the same image as a
positive pair~\citep{simclr}.
BYOL predicts one view's embedding from
another~\citep{byol}, while DINO matches teacher and
student output distributions across views~\citep{dino}.
The InfoMin principle favors views that share little
information beyond what the task needs~\citep{infomin}.

General-purpose visual pretraining objectives may overlook
distinctions that are essential for downstream tasks.
Recent work explores learning visual representations
directly through task-aligned objectives.
Kimi K3 trains its vision encoder from scratch through
next-token prediction, achieving comparable visual
performance to a pretrained initialization with improved
training stability~\citep{kimi2026k3}.
In robotics, CAIP learns visual representations through
contrastive action-image pretraining~\citep{sharma2026caip},
while $\pi_1$ incorporates action prediction and contrastive
action supervision into visual pretraining~\citep{pi2026pi1}.
In Roll-JEPA, action supervision directly shapes both
the current representation and the future prediction
target, encouraging the encoder to preserve distinctions
relevant to control.

In visual control, data augmentation can improve
robustness to appearance changes~\citep{rad,soda}.
SPR independently augments observations for
action-conditioned prediction of future
representations~\citep{spr}.
A cue such as background color can remain predictable
throughout a demonstration yet be irrelevant to control.
The augmented variant of Roll-JEPA independently transforms
current and future images to weaken such correlations
while preserving the action labels.

\subsection{Joint-Embedding Predictive Architectures}

I-JEPA and V-JEPA use momentum encoders to construct prediction
targets~\cite{assran2023ijepa,vjepa}, while DINO-WM and V-JEPA~2-AC
learn dynamics over frozen visual features~\cite{dinoWM,vjepa2}.
Other strategies for preventing collapse include stopping
target gradients~\cite{simSiam}, regularizing variance and
covariance~\cite{vicReg}, and constraining the embedding
distribution~\cite{leJEPA,maes2026lewm}.

Actions can also shape the representation.
Inverse dynamics methods infer actions from observed
transitions~\cite{deltaJEPA,contrastiveInverseJEPA}.
JEPA Policy pairs action prediction with a detached future
target~\cite{xu2026jepapolicy}.
E2EWAM reports collapse in its unregularized model even when
action gradients reach the world model~\cite{e2eWAM}.
In Roll-JEPA, the future prediction loss updates both embeddings.
A shared head predicts the subsequent expert action chunk
from each embedding, providing supervision at both time
steps without a dedicated anti-collapse loss.

\subsection{Future Prediction for Policy Learning}

Policies can act on generated plans or subgoals~\cite{unipi,susie,seer}.
World-action models jointly predict actions and visual
outcomes~\cite{gr1,gr2,videoVLA,rt26motus,dreamZero}, sometimes
restricting video prediction to training~\cite{uva,uwm,rt26fast}.
Other policies reuse pretrained embeddings~\cite{jepaVLA}
or predict future visual features~\cite{flare,clemente2026lajepa,vlaJEPA},
proprioceptive embeddings~\cite{actJEPA}, or task-stage
representations~\cite{stageWAM}.

For policies that predict action chunks~\cite{act,openvlaOFT},
a single future target can be predicted in one or more steps.
LiLa-WAM supervises the visual outcome at the chunk
endpoint~\cite{lilaWAM}, while JAM predicts average latent
velocities over two intervals~\cite{meng2026jam}.
Building on action-conditioned dynamics~\cite{lewamFu} and
multi-step prediction~\cite{pbl,efficientZero}, Roll-JEPA
applies a shared predictor to successive action blocks.
We vary the number of updates at a fixed horizon, supervise
only the final embedding, and predict the full action chunk
in parallel.

\section{Method}

In designing Roll-JEPA, we pursue simplicity in both
architecture and optimization while preserving the ability
to learn compact, control-relevant representations.
We employ future latent prediction as a training-time
regularizer that implicitly promotes representation compression.
Action supervision encourages the retention of information
essential for control and counteracts representation collapse.
Three principles guide our design.

\smallskip
\noindent\textbf{Architectural simplicity.}
Roll-JEPA consists of a shared encoder, an action head,
and a latent predictor.
We optimize two objectives, action prediction and
future latent prediction, without explicit anti-collapse
regularization.

\noindent\textbf{End-to-end optimization.}
The current and future observations share an encoder.
Both losses backpropagate through both representations.
The future target therefore receives gradients directly,
without a separate target encoder, a stop-gradient operation,
or an exponential moving average of the encoder weights.

\smallskip
\noindent\textbf{Complementary supervision for representation learning.}
Predictability alone does not guarantee control relevance.
We therefore impose action supervision on both current and
future representations, encouraging the encoder to preserve
distinctions essential for control.

\subsection{Shared observation encoder}
\label{sec:rolljepa_encoder}

We sample two observations $o_t$ and $o_{t+h}$ from the same
expert demonstration.
Let $A_s=(a_s,\ldots,a_{s+h-1})$ denote the chunk of $h$
normalized expert actions starting at $s$.
The expert executes $A_t$ between the two observations and
$A_{t+h}$ after the second.
We encode both observations with the same network $E_\theta$,
yielding
\begin{equation}
    z_s=E_\theta(o_s)\in\mathbb{R}^d,
    \qquad s\in\{t,t+h\}.
    \label{eq:rolljepa_encode}
\end{equation}

With ResNet-18~\citep{he2016deep}, we flatten the final feature
map into spatial tokens, normalize them, and project them to
the adapter width.
A self-attention adapter processes these tokens together with
a learned query.
We retain the normalized query output as the representation
of each view.
With a vision transformer (ViT)~\citep{dosovitskiy2021image},
we use the \textnormal{[CLS]} token after the final layer
normalization, with no additional adapter.
For multiple cameras, we encode each view with shared weights
and concatenate the resulting vectors.

\subsection{Action supervision at both time steps}
\label{sec:rolljepa_action}

We train a shared action head $\pi_\phi$ to predict $A_t$
from $z_t$ and $A_{t+h}$ from $z_{t+h}$.
For the second chunk, the head receives the embedding of the
\emph{observed} future state.
The corresponding action gradient reaches the prediction
target without passing through the latent rollout.

The context $c_s$ consists of a learned task embedding and
optional proprioceptive measurements at time $s$.
Let $\ell_s=\ell_{\mathrm{act}}(\pi_\phi;z_s,c_s,A_s)$
denote the action loss at $s$.
The combined action objective is
\begin{equation}
    \mathcal L_{\mathrm{act}}
    =\ell_t+\lambda_{\mathrm{next}}\ell_{t+h}.
    \label{eq:rolljepa_action}
\end{equation}

For the default regression policy, we minimize the mean
absolute error over $h$ steps and $d_a$ action coordinates,
\begin{equation}
    \widehat A_s=\pi_\phi(z_s,c_s),\qquad
    \ell_s=\frac{1}{h d_a}\sum_{j=0}^{h-1}
    \bigl\|\widehat A_s[j]-a_{s+j}\bigr\|_1 .
    \label{eq:rolljepa_l1}
\end{equation}

An MLP head outputs the entire chunk in one pass.
A Transformer head uses one learned query per action step.
For conditional flow matching~\citep{lipman2023flow},
a velocity prediction loss replaces Eq.~\eqref{eq:rolljepa_l1}
at both times.
The head also receives an interpolated action chunk and
the flow time.
The latent prediction objective is unchanged.
At deployment, the policy executes the first $m\leq h$
actions of each chunk before replanning from a new observation.

\subsection{Temporally factorized latent prediction}
\label{sec:rolljepa_rollout}

Directly predicting $z_{t+h}$ from $z_t$ requires the
predictor to model the cumulative effect of $h$ actions
in a single update.
With a lightweight MLP, limited predictive capacity may
encourage the encoder to suppress control-relevant features
whose evolution is difficult to predict over long horizons.
Assuming time-homogeneous dynamics, we factorize this
prediction into a sequence of shorter latent transitions
using a shared predictor.

Specifically, we divide the expert action sequence $A_t$
into $n$ consecutive blocks of $k$ actions, with $h=nk$.
Starting from $z_t$, we recursively apply the shared
predictor $P_\psi$ to each block,
\begin{equation}
    \begin{aligned}
        B_i &= (a_{t+ik},\ldots,a_{t+(i+1)k-1}),\\
        u_0 &= z_t,\qquad
        u_{i+1}=P_\psi(u_i,B_i),
        \quad i=0,\ldots,n-1 .
    \end{aligned}
    \label{eq:rolljepa_rollout}
\end{equation}

Our predictor projects each flattened action block
through a linear layer, concatenates the result with
$u_i$, and passes the joint vector through an MLP
to obtain $u_{i+1}$.

We supervise only the final prediction
$\widehat z_{t+h}=u_n$ with the mean squared error
\begin{equation}
    \mathcal L_{\mathrm{future}}
    =\frac{1}{d}
    \bigl\|\widehat z_{t+h}-z_{t+h}\bigr\|_2^2 .
    \label{eq:rolljepa_future}
\end{equation}

Following prior work on differentiable world
models~\citep{schrittwieser2020muzero,liao2026supermimic},
we use backpropagation through time (BPTT) to propagate
gradients from the final prediction loss through all
$n$ recurrent updates.
This formulation requires no intermediate observation
encodings and allows us to vary the number of updates
while keeping the prediction horizon $h$ fixed.
Direct prediction corresponds to $n=1$.

\subsection{Joint optimization}
\label{sec:rolljepa_optimization}

We jointly optimize the encoder, action head, and predictor
using
\begin{equation}
    \mathcal L=\mathcal L_{\mathrm{act}}
    +\lambda_{\mathrm{future}}\mathcal L_{\mathrm{future}}
    =\ell_t+\lambda_{\mathrm{next}}\ell_{t+h}
    +\lambda_{\mathrm{future}}\mathcal L_{\mathrm{future}} .
    \label{eq:rolljepa_total}
\end{equation}

We set $\lambda_{\mathrm{next}}=\lambda_{\mathrm{future}}=1$
by default.
We exclude padded actions from the action losses and compute
the latent loss only for pairs with a valid future observation.

The latent loss updates the shared encoder through both the
rollout from $z_t$ and the target $z_{t+h}$.
Each embedding also receives a gradient from the action loss
at its own time step.

\section{Theoretical Analysis}
\label{sec:rj_theory}

A constant embedding is perfectly predictable.
What makes a visual distinction worth retaining for control?
We analyze the deterministic $\ell_1$ policy on valid demonstration
windows. Write $\mathcal A=\mathbb E[\mathcal L_{\mathrm{act}}]$,
$\mathcal P=\mathbb E[\mathcal L_{\mathrm{future}}]$, and
$J=\mathcal A+\lambda_{\mathrm{future}}\mathcal P$.

\subsection{Compression Without Collapse}
\label{sec:rj_retention}

We assess each direction by comparing optimal risks with and
without it~\citep{williamson2023importance}.
Fix the encoder and remove direction $i$ from both $z_t$ and
$z_{t+h}$ without rescaling the remaining coordinates.
After refitting the action head and predictor, let $g_i$ be the
increase in $\mathcal A$ and $\delta_i$ the signed reduction in
$\mathcal P$. Let $\mathcal A_{\mathrm{ctx}}$ be the infimum of
$\mathcal A$ over shared rules using only $c_s$.

\begin{rjprop}
\label{prop:rj_retention}
Retaining $i$ strictly lowers the optimal joint risk if and only if
\begin{equation}
  g_i > \lambda_{\mathrm{future}}\delta_i .
  \label{eq:rj_keep}
\end{equation}
A constant visual encoder is strictly suboptimal if some feasible
model satisfies
\begin{equation}
  \mathcal A_{\mathrm{ctx}}-\mathcal A
  > \lambda_{\mathrm{future}}\mathcal P .
  \label{eq:rj_gap}
\end{equation}
\end{rjprop}

If $g_i=0$ and $\delta_i>0$, any positive prediction weight
favors removing $i$. A direction can also reduce prediction
risk ($\delta_i<0$) by helping predict other features.
The second inequality excludes complete collapse at a global
optimum when the action benefit of vision exceeds its weighted
prediction cost (Appendix~\ref{app:rj_retention}).

\subsection{Representation Compactness and Robustness}
\label{sec:rj_nuisance}

We distinguish appearance changes from changes in task
content~\citep{vonkugelgen2021content}.
Let $S$ specify the future physical state, context, and expert actions.
For $z_{t+h}$, let $V$ be the total variance per coordinate and
$V_{\mathrm{nuis}}$ the average variance per coordinate across
renderings of the same $S$. Let $\Delta$ be the reduction in mean
absolute error over the best context-only rule on the first $m$
actions of $A_{t+h}$.

\begin{rjprop}
\label{prop:rj_variance}
Suppose $\Delta>0$ and the first $m$ actions predicted by
$\pi_\phi$ are $L$-Lipschitz at fixed context, from root mean
square latent distance to mean absolute action distance.
If at least a fraction $\kappa>0$ of $V_{\mathrm{nuis}}$ remains
unpredictable given $(S,z_t,A_t)$, then
\begin{equation}
  V_{\mathrm{nuis}}\le \frac{\mathcal P}{\kappa},
  \qquad
  V\ge \frac{\Delta^2}{L^2},
  \qquad
  \frac{V_{\mathrm{nuis}}}{V}
  \le \frac{L^2\mathcal P}{\kappa\Delta^2}.
  \label{eq:rj_variance}
\end{equation}
\end{rjprop}

Future prediction limits unpredictable variation, while the
action advantage requires nonzero variance.
The nuisance fraction $V_{\mathrm{nuis}}/V$ is invariant
to uniform rescaling.
A persistent background can escape the prediction penalty
if the rollout inputs reveal it.
Appendix~\ref{app:rj_nuisance} bounds action sensitivity
and, when $\mathbb E[z_{t+h}\mid S]$ lies near
a low-dimensional subspace, the variance outside the
leading principal directions.

\begin{table}[!htbp]
\centering
\caption{
\textbf{Model size and manipulation success on LIBERO
and LIBERO-Plus.}
Aug.\ denotes training with image augmentation.
}
\label{tab:rj_plus_comparison}

\setlength{\tabcolsep}{4.1pt}
\renewcommand{\arraystretch}{1.08}

\resizebox{\linewidth}{!}{%
\begin{tabular}{lrrrrrrrrrr}
\toprule
& & & \multicolumn{8}{c}{LIBERO-Plus} \\
\cmidrule(l){4-11}
Method
& Params (M)
& LIBERO
& Camera
& Robot
& Lang.
& Light
& BG
& Noise
& Layout
& Total \\
\midrule

$\pi_{0}$
& 3,300
& 94.2 & 13.8 & 6.0 & 58.8 & 85.0
& 81.4 & 79.0 & 68.9 & 53.6 \\

$\pi_{0}$ (rerun)
& 3,300
& 91.3 & 61.0 & 40.8 & 63.5 & 89.3
& 84.1 & 80.1 & 76.4 & 69.4 \\

$\pi_{0}$-FAST
& 3,300
& 85.5 & 65.1 & 21.6 & 61.0 & 73.2
& 73.2 & 74.4 & 68.8 & 61.6 \\

$\pi_{0.5}$
& 3,300
& 96.9 & 75.4 & \underline{77.5}
& 85.6 & \textbf{96.9}
& \underline{94.6} & 89.7
& \textbf{85.7} & \underline{85.7} \\

OpenVLA-OFT-m
& 7,000
& 97.6 & 55.6 & 21.7 & 81.0 & 92.7
& 91.0 & 78.6 & 68.7 & 67.9 \\

UniVLA
& 7,000
& 95.2 & 1.8 & 46.2 & 69.6 & 69.0
& 81.0 & 21.2 & 31.9 & 42.9 \\

RIPT-VLA
& 7,000
& 97.5 & 55.2 & 31.2 & 77.6 & 88.4
& 91.6 & 73.5 & 74.2 & 68.4 \\

X-VLA
& 900
& 98.1 & 23.4 & \textbf{89.7}
& 75.7 & 88.2 & \textbf{96.0}
& 62.7 & 71.8 & 71.4 \\

HoloBrain-0-GD
& 184
& 96.7 & 65.5 & 58.2 & 78.7 & 88.1
& 90.3 & 66.9 & 79.5 & 74.0 \\

ABot-M0
& 4,200
& \textbf{98.6} & 60.4 & 67.9
& 86.4 & 96.2 & 91.6
& 86.4 & 82.6 & 80.5 \\

\midrule

VLA-JEPA
& 2,000
& 97.2 & 64.2 & 67.7
& 88.1 & 91.8 & 93.4
& 65.8 & \underline{83.9} & 77.9 \\

\midrule

GE-Act
& 2,200
& 94.4 & 60.7 & 77.0 & 77.4 & 95.8
& 86.0 & 90.9 & 80.2 & 80.3 \\

Cosmos-Policy
& 2,000
& \underline{98.5}
& 75.8
& 63.3 & 81.7
& \underline{96.5}
& 88.9 & 92.7
& 82.2 & 82.2 \\

Fast-WAM
& 6,000
& 97.6 & 16.4 & 44.5 & 68.9 & 78.2
& 53.7 & 37.7 & 60.7 & 51.5 \\

\midrule

\textbf{Roll-JEPA}
& \textbf{23}
& 96.7
& \underline{97.7}
& 58.6
& \underline{97.9}
& 76.8
& 37.1
& \underline{97.9}
& 72.6
& 79.0 \\

\rowcolor{oursblue}
\textbf{Roll-JEPA + Aug.}
& \textbf{23}
& 97.3
& \textbf{100.0}
& 67.2
& \textbf{100.0}
& 94.1
& 61.3
& \textbf{100.0}
& 73.5
& \textbf{86.1} \\

\bottomrule
\end{tabular}%
}

\par\smallskip
\begin{minipage}{\linewidth}
\footnotesize
We report baseline results following
\citet{zhang2026wamrobustness,lee2026cotinyvla,lin2026holobrain,
wang2026unitas}.
\end{minipage}

\end{table}

\section{Experiments}
\label{sec:experiments}

We evaluate \textbf{Roll-JEPA} to investigate how
compact representations contribute to efficient
and generalizable robot manipulation.
Our experiments address three central questions.

\noindent\textbf{Q1. How far can small robot policies go?}
Can a policy with only tens of millions of parameters
achieve competitive performance across diverse
manipulation tasks?

\noindent\textbf{Q2. Does future prediction improve robustness?}
How does the policy respond to changes in appearance,
object layout, and the initial robot state?

\noindent\textbf{Q3. What information survives compression?}
How do future prediction and action supervision
jointly shape the learned representations?
Can the policy still act using only the leading principal
components of its representation, and which channels
most influence its actions?

We investigate these questions through evaluations
across five simulation benchmarks and real-world
precision manipulation tasks, complemented by
controlled ablations and analyses of the learned
representations.

\providecolor{oursblue}{RGB}{235,243,251}
\providecommand{\RJpreviewbreak}{}

\subsection{Experimental Setup}
\label{sec:exp_setup}

\paragraph{Simulation Benchmarks.}
We jointly train a single policy on all selected tasks within each
environment. Unless otherwise specified, we run 50 trials per task.
On LIBERO~\citep{liu2023libero}, we train on 40 tasks spanning
the Goal, Spatial, Object, and LIBERO-10 suites.
We evaluate the same policies on LIBERO-Plus~\citep{fei2026liberoplus}
without fine-tuning, with one trial for each of the 10{,}030 instances.
On Meta-World MT50~\citep{yu2020metaworld}, we report two averages,
giving equal weight either to the 50 tasks or to the four difficulty
tiers.
On RoboTwin~2.0~\citep{chen2025robotwin2}, we use 50 clean and
500 randomized demonstrations for each of 50 tasks and evaluate
the same checkpoint in clean (CR2C) and randomized (CR2R) scenes.
On DexJoCo~\citep{wang2026dexjoco}, we train on the six single-arm
tasks and evaluate with randomized object placement
(\texttt{rand-obj}).

\paragraph{Implementation Details.}
We use AdamW~\citep{loshchilov2019adamw} throughout.
\textbf{Each policy in our simulation and real-world experiments
can be trained on a single NVIDIA RTX~5090 GPU.}
On LIBERO, the policy receives a $224\times224$ wrist image,
proprioception, and a task ID.
On MT50, we use the \texttt{corner} and \texttt{behindGripper}
views. On DexJoCo, we use head and wrist cameras.
Both benchmarks use $224\times224$ images from each view.
On RoboTwin~2.0, we use a single $320\times240$ head camera.

In our main LIBERO and MT50 experiments, an ImageNet-pretrained
ResNet-18~\citep{he2016deep} and a self-attention adapter map
each image to one 384-dimensional token. The adapter has four
layers on LIBERO and three on MT50. For multiple views, we share
the encoder and concatenate the resulting tokens.
On LIBERO, we unfreeze the backbone at epoch~30 by default.
For the augmented variant, we independently perturb the current
and future images using Gaussian noise or changes in brightness,
contrast, or saturation.

By default, we unroll the shared latent predictor for $n=4$
updates, each conditioned on $k=h/4$ consecutive expert actions.
At inference, the policy predicts $h$ actions and executes the
first $m$ before replanning. We use $(h,m)=(16,9)$ on LIBERO
and LIBERO-Plus, $(8,4)$ on MT50, $(32,16)$ on RoboTwin~2.0,
and $(24,12)$ on DexJoCo.

\paragraph{Real-World Evaluation.}
We evaluate two tasks that demand precise gripper placement.
For insertion, the robot aligns a Lightning plug with its port
and inserts it.
For block stacking, the robot grasps a wooden cube with a
side length of 9\,mm and stacks it on a second cube.
We collect 600 demonstrations for insertion and 400 for
block stacking, and evaluate each policy over 50 trials per task.
We use a six-degree-of-freedom AgileX PiPER arm, a
parallel-jaw gripper, and two third-person Intel RealSense D435
cameras.
The controller sends absolute joint angle targets and
a continuous gripper command at 30\,Hz.
We run inference asynchronously and apply B-spline smoothing
to the predicted trajectories to reduce motion
jitter~\citep{yang2026abpolicy}.

\begin{figure}[!htbp]
    \centering
    \includegraphics[width=\linewidth]{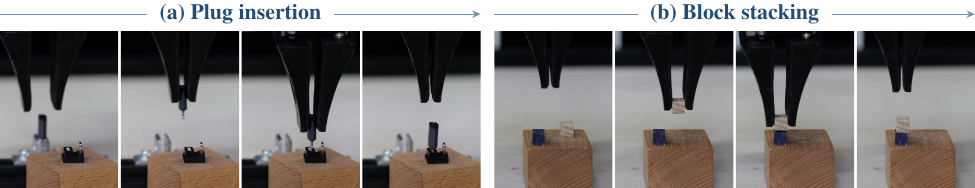}
    \caption{
    \textbf{Real-world precision manipulation with Roll-JEPA.}
    \textbf{(a)} The robot grasps a Lightning plug, aligns it
    with the port, and inserts it.
    \textbf{(b)} The robot picks up a 9\,mm wooden cube and
    stacks it on a second cube.
    Each sequence proceeds from left to right.
    }
    \label{fig:rolljepa_real_world}
\end{figure}

\RJpreviewbreak
\subsection{Manipulation Performance of Small Policies}
\label{sec:rj_performance}

\paragraph{LIBERO and LIBERO-Plus.}
Table~\ref{tab:rj_plus_comparison} reports 23M parameters
for Roll-JEPA. At inference, we discard the latent predictor
and use approximately 20M parameters. Without augmentation,
joint training on one RTX~5090 GPU takes about two hours
and yields 96.7\% success on LIBERO. With augmentation, a single
checkpoint achieves 1{,}946 successes in 2{,}000 trials on
LIBERO (97.3\%) and 8{,}635 in 10{,}030 trials on LIBERO-Plus
(86.1\%).
Roll-JEPA scores 0.4 percentage points above $\pi_{0.5}$ on each
benchmark with less than 1\% of its reported parameters.
Success varies substantially across appearance changes, from
61.3\% on new backgrounds to 94.1\% under new lighting. The camera and language perturbations affect
the external view and instruction text, which our policy does
not use.

\begin{table}[!htbp]
\centering
\caption{\textbf{Model size and manipulation success on Meta-World MT50.}
}
\label{tab:rj_mt50_main}
\small
\setlength{\tabcolsep}{3pt}
\renewcommand{\arraystretch}{1.10}
\begin{tabularx}{\linewidth}{l*{7}{>{\raggedleft\arraybackslash}X}}
\toprule
& & \multicolumn{4}{c}{Task difficulty}
& \multicolumn{2}{c}{Average} \\
\cmidrule(lr){3-6}\cmidrule(l){7-8}
Method & Params (M) & Easy & Medium & Hard & Very Hard & By tier & By task \\
\midrule
DP & 100 & 23.1 & 10.7 &  1.9 &  6.1 & 10.5 & 16.1 \\
$\pi_0$ & 3,300 & 71.8 & 48.2 & 41.7 & 30.0 & 47.9 & 58.8 \\
starVLA & 4,680 & 85.7 & 60.0 & 46.7 & 44.0 & 59.1 & 71.2 \\
SmolVLA & 2,250 & 87.1 & 51.8 & 70.0 & 64.0 & 68.2 & 75.0 \\
RoboTron-Mani & 4,000 & 85.5 & 67.7 & 76.7 & 81.0 & 77.7 & 80.1 \\
Evo-1 & 770 & 89.2 & 76.8 & 77.2 & 79.2 & 80.6 & 84.0 \\
Evo-Depth & 900 & 83.1 & 84.7 & 87.3 & 82.4 & 84.4 & 83.9 \\
LA4VLA & 1,000 & 88.9 & \textbf{94.5} & 66.7 & \textbf{100.0} & 87.5 & 88.6 \\
FabriVLA & 880 & \underline{95.0} & 88.2 & 86.7 & 90.0 & \underline{90.0} & \textbf{92.0} \\
Evo-World & 870 & 93.2 & \underline{89.1} & \underline{88.3}
& \underline{94.0} & \textbf{91.1} & \underline{91.8} \\
\midrule
\rowcolor{oursblue}
\textbf{Roll-JEPA (Ours)} & \textbf{28} & \textbf{96.4} & 83.6 & \textbf{89.7} & 85.6 & 88.8 & 91.7 \\
\bottomrule
\end{tabularx}
\par\smallskip
\begin{minipage}{\linewidth}
\footnotesize
\emph{By tier} and \emph{By task} denote the unweighted
mean success rates across the four difficulty tiers
and all 50 tasks, respectively.
Baseline parameter counts and tier scores follow~\citep{zhong2026evoworld}; baseline task averages are weighted by tier size~\citep{tang2026alam}.
\end{minipage}
\end{table}

\paragraph{Meta-World MT50.}
The 28M-parameter policy averages 91.7\% over all tasks, close to
Evo-World (91.8\%) and FabriVLA (92.0\%), each with about 38 times
as many parameters (Table~\ref{tab:rj_mt50_main}).
Roll-JEPA leads on Easy and Hard. Its 96.4\% success on the 28
Easy tasks contributes heavily to the task average. When all tiers
receive equal weight, Roll-JEPA averages 88.8\% compared with
91.1\% for Evo-World, which performs better on Medium and Very Hard.

\RJpreviewbreak

\begin{table}[!htbp]
\centering
\caption{
\textbf{Manipulation performance and training hardware
on RoboTwin 2.0.}
All policies are jointly trained across 50 tasks using
50 clean and 500 randomized demonstrations per task.
}
\label{tab:rj_rt_performance}

\small
\setlength{\tabcolsep}{3.5pt}
\renewcommand{\arraystretch}{1.15}

\begin{tabularx}{\linewidth}{
@{}>{\raggedright\arraybackslash}Xrcrr@{}}

\toprule
Method & Params (M) & Training GPUs
& CR2C (\%) & CR2R (\%) \\
\midrule

$\pi_0$
& 3,300 & -- & 65.9 & 58.4 \\

X-VLA
& 900 & -- & 72.8 & 72.8 \\

$\pi_{0.5}$
& 3,300 & -- & 82.7 & 76.8 \\

Efficient-WAM-RT
& 1,000 & -- & 83.1 & 82.0 \\

ABot-M0
& 4,200 & -- & 86.1 & 85.1 \\

Efficient-WAM
& 1,000 & -- & 86.7 & 85.7 \\

TurboVLA
& 400 & $8\times$ H100 & 88.0 & 88.1 \\

DFM-WAM w/o embodied PT
& 2,300 & -- & 88.5 & 88.3 \\

Motus
& 8,000 & -- & 88.7 & 87.0 \\

\midrule

\rowcolor{oursblue}
\textbf{Roll-JEPA (Ours)}
& \textbf{26}
& $\mathbf{1\times}$ \textbf{RTX 5090}
& 86.3 & 83.7 \\

\bottomrule
\end{tabularx}

\par\smallskip
\begin{minipage}{\linewidth}
\footnotesize
CR2C and CR2R denote evaluation in clean and randomized
scenes after mixed training, respectively.
Baseline results, model sizes, and hardware follow the respective
reports~\citep{rt26eff,rt26dfm,rt26motus,lin2026holobrain,rt26fast,rt26ab,rt26turbo}.
PT denotes pretraining.
\textbf{Roll-JEPA requires only 10.9\,GB of GPU memory
during training.}
\end{minipage}

\end{table}

\paragraph{Bimanual manipulation and training cost.}
On RoboTwin~2.0, a single 26M-parameter policy reaches 86.3\%
in clean scenes and 83.7\% in randomized scenes
(Table~\ref{tab:rj_rt_performance}).
With less than 1\% of ABot-M0's reported parameters, Roll-JEPA
scores 0.2 points higher in clean scenes and 1.4 points lower in
randomized scenes. Both scene types appear in training.
Joint training on 27{,}500 demonstrations takes about 23 hours on
a single RTX~5090 and uses 10.9\,GB of GPU memory.

\begin{table}[!htbp]
\centering
\caption{
\textbf{Single-arm manipulation on DexJoCo
under \texttt{rand-obj} (\%).}
We average success rates over the six single-arm tasks.
We group policies by their training tasks.
}
\label{tab:rj_dexjoco}

\begingroup
\footnotesize
\setlength{\tabcolsep}{2.2pt}
\renewcommand{\arraystretch}{1.24}

\begin{tabularx}{\linewidth}{
>{\raggedright\arraybackslash}X
*{8}{>{\raggedleft\arraybackslash}p{.084\linewidth}}}

\toprule

Method
& \shortstack[r]{Params\\(M)}
& \shortstack[r]{Click\\Mouse}
& \shortstack[r]{Fold\\Glasses}
& \shortstack[r]{Hammer\\Nail}
& \shortstack[r]{Pick\\Bucket}
& \shortstack[r]{Pinch\\Tongs}
& \shortstack[r]{Water\\Plant}
& Avg. \\

\midrule

\addlinespace[1.2pt]

DP-T
& $\sim$100
& 38.7 & 11.3 & 58.7 & 55.3
& 6.0 & 60.0 & 38.3 \\

$\pi_{0.5}$
& 3,300
& 48.0 & 28.0 & 74.7 & 60.7
& 44.0 & 79.3 & 55.8 \\

KIWI
& --
& 64.0 & 44.7 & 57.3 & 83.3
& 44.7 & 76.0 & 61.7 \\

InternVLA-A1.5
& $\sim$3,000
& 62.0 & 46.0 & 60.0 & 78.0
& 56.0 & 70.0 & 62.0 \\

AFCE
& --
& 54.7 & 62.0 & 86.7 & 80.7
& 5.3 & 84.7 & 62.3 \\

$\pi_{0.5}$
& 3,300
& 60.0 & 38.0 & 84.7 & 67.3
& 43.3 & 88.7 & 63.7 \\

\midrule

\addlinespace[1.2pt]

\rowcolor{oursblue}
\textbf{Roll-JEPA (Ours)}
& \textbf{28}
& 86.0 & 48.0 & 60.0 & 84.0
& 20.0 & 88.0 & 64.3 \\

\bottomrule
\end{tabularx}
\endgroup

\par\smallskip
\begin{minipage}{\linewidth}
\footnotesize
Baseline success rates follow prior
studies~\citep{wang2026dexjoco,bai2026kiwi,
zhu2026sagevla,lin2026afce}.
\end{minipage}

\end{table}

\paragraph{Dexterous manipulation.}
With only 28M parameters, Roll-JEPA achieves
64.3\% success across six single-arm dexterous
manipulation tasks on DexJoCo
(Table~\ref{tab:rj_dexjoco}).
It achieves performance comparable to the
re-evaluated $\pi_{0.5}$ (63.7\%) with less than
1\% of its parameter count.
Roll-JEPA performs particularly well on Click Mouse,
Pick Bucket, and Water Plant, achieving success rates
of 86.0\%, 84.0\%, and 88.0\%, respectively.
These results extend the effectiveness of compact
policies to high-dimensional dexterous control.

\paragraph{Real-world precision manipulation.}
We evaluate the effect of future latent prediction
on two real-world tasks requiring precise gripper
alignment (Fig.~\ref{fig:rolljepa_real_world}).
Adding future prediction improves success from
58.0\% to 68.0\% on plug insertion and from
64.0\% to 76.0\% on block stacking
(Table~\ref{tab:rj_real_world_results}).
Across both tasks, Roll-JEPA achieves an overall
success rate of 72.0\%, improving upon the policy
without future prediction by 11.0 percentage points.
These results suggest that the benefits of future
latent prediction extend to real-world manipulation
requiring fine-grained spatial precision.

\begin{table}[!htbp]
\centering
\caption{
\textbf{Real-world precision manipulation results.}
We report success rates
over 50 rollouts.
}
\label{tab:rj_real_world_results}

\small
\setlength{\tabcolsep}{5pt}
\renewcommand{\arraystretch}{1.15}

\begin{tabularx}{\linewidth}{
    l
    *{3}{>{\centering\arraybackslash}X}
}
\toprule
Method & Plug insertion & Block stacking & Overall \\
\midrule

No future loss
& 58.0 (29/50)
& 64.0 (32/50)
& 61.0 (61/100) \\

\rowcolor{oursblue}
\textbf{Roll-JEPA}
& \textbf{68.0} (34/50)
& \textbf{76.0} (38/50)
& \textbf{72.0} (72/100) \\

\bottomrule
\end{tabularx}
\end{table}

\begin{table}[!htbp]
\centering
\caption{
\textbf{Visual backbones and pretraining on LIBERO.}
We report the success rate across 40 manipulation tasks.
}
\label{tab:rj_libero_backbones}

\small
\setlength{\tabcolsep}{6pt}
\renewcommand{\arraystretch}{1.15}

\begin{tabularx}{0.85\linewidth}{
    p{0.28\linewidth}
    >{\raggedright\arraybackslash}X
    r
}
\toprule
Visual backbone & Training & Success (\%) \\
\midrule

ViT
& Trained from scratch
& 93.85 \\

ResNet-18
& Trained from scratch
& 93.50 \\

\midrule

ResNet-18
& ImageNet-pretrained (frozen)
& 92.95 \\

\rowcolor{oursblue}
\textbf{ResNet-18}
& \textbf{ImageNet-pretrained (unfrozen)}
& \textbf{96.70} \\

\bottomrule
\end{tabularx}
\end{table}

We investigate whether Roll-JEPA can learn effective
visual representations directly from robot demonstrations
(Table~\ref{tab:rj_libero_backbones}).
When trained from scratch, ViT and ResNet-18 achieve
93.85\% and 93.50\% success on LIBERO, respectively.
Both perform comparably to a frozen ImageNet-pretrained
ResNet-18 (92.95\%).
Allowing the pretrained backbone to adapt during training
yields the highest success rate of 96.70\%.
These results suggest that Roll-JEPA can learn effective
representations for manipulation without visual
pretraining, while benefiting from adapting pretrained
representations to the control task.

\RJpreviewbreak
\subsection{Generalization and Robustness on LIBERO-Plus}
\label{sec:liberoplus}

\begin{figure}[!htbp]
    \centering
    \includegraphics[width=0.92\linewidth]{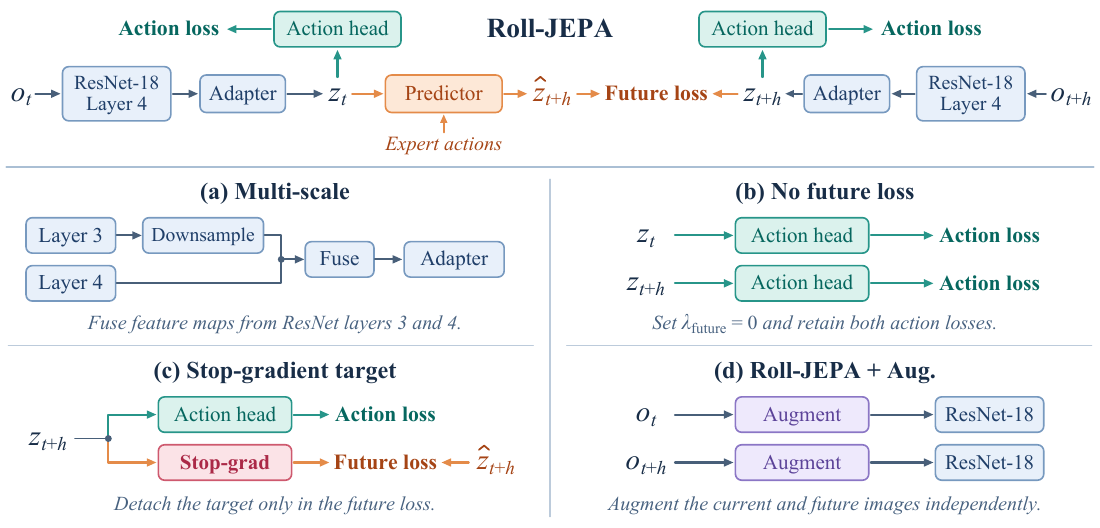}
    \caption{\textbf{Architectural variants of Roll-JEPA.}
    The top panel illustrates the standard Roll-JEPA architecture.
    The four lower panels highlight the key modifications in each
    ablation, including (a) multi-scale feature fusion,
    (b) removal of future latent supervision,
    (c) gradient detachment of the future prediction target,
    and (d) independent image augmentation.
    All variants retain action supervision at both observation times.}
    \label{fig:rj_ablation_variants}
\end{figure}

We vary how the policy learns from future observations while
keeping both action losses active (Fig.~\ref{fig:rj_ablation_variants}).
Each configuration uses one training seed.

\begin{table}[!htbp]
\centering
\caption{
\textbf{Ablation studies on LIBERO and LIBERO-Plus (\%).}
All variants use a ResNet-18 and retain action supervision
at both observation times.
}
\label{tab:rj_plus_ablation}

\small
\setlength{\tabcolsep}{2.6pt}
\renewcommand{\arraystretch}{1.12}

\begin{tabularx}{\linewidth}{
    l
    *{10}{>{\raggedleft\arraybackslash}X}
}
\toprule

& \multicolumn{5}{c}{LIBERO}
& \multicolumn{5}{c}{LIBERO-Plus} \\

\cmidrule(lr){2-6}
\cmidrule(l){7-11}

Variant
& Goal & Spatial & Object & Long & Avg.
& Goal & Spatial & Object & Long & Total \\

\midrule

Multi-scale
& 97.0 & 97.8 & 98.4 & \textbf{93.0} & 96.6
& 83.9 & 88.3 & 79.8 & 64.2 & 79.0 \\

\midrule

No future loss
& 93.6 & 97.4 & 98.0 & 83.8 & 93.2
& 74.3 & 77.9 & 75.7 & 48.9 & 69.1 \\

Stop-gradient target
& 95.4 & 96.4 & 97.8 & 86.8 & 94.1
& 77.2 & 80.9 & 70.9 & 50.7 & 69.9 \\

Roll-JEPA
& 97.6 & 98.6 & 98.6 & 92.0 & 96.7
& 79.9 & 82.3 & 83.2 & 70.7 & 79.0 \\

\rowcolor{oursblue}
\textbf{Roll-JEPA + Aug.}
& \textbf{98.4}
& \textbf{99.2}
& \textbf{98.8}
& 92.8
& \textbf{97.3}
& \textbf{86.8}
& \textbf{92.7}
& \textbf{87.7}
& \textbf{77.5}
& \textbf{86.1} \\

\bottomrule
\end{tabularx}

\par\smallskip
\begin{minipage}{\linewidth}
\footnotesize
LIBERO-Plus totals pool all 10{,}030 trials.
We report epoch~48 for Roll-JEPA + Aug.\ and epoch~44
for all other rows.
\end{minipage}
\end{table}

\paragraph{Future prediction improves transfer most on long tasks.}
Without augmentation, future prediction improves all four suites
on both benchmarks (Table~\ref{tab:rj_plus_ablation}).
The gain is larger on LIBERO-Plus (9.9 points) than on LIBERO
(3.5 points). On LIBERO-10 under perturbations, success rises
from 48.9\% to 70.7\%.

\paragraph{The gradient through the target matters.}
We detach $z_{t+h}$ only in the prediction loss.
The action head still trains the encoder at both times, and
gradients flow through every predictor update.
Detaching the target reduces LIBERO-Plus success from 79.0\% to
69.9\%, close to the 69.1\% achieved without future prediction.
Across 10{,}030 trials, the net gain over this baseline falls
from 994 successes to 76 when we detach the target. Most of the
benefit therefore comes from allowing prediction gradients to
shape the future embedding.

\paragraph{Feature fusion redistributes gains across tasks.}
Fusing the last two ResNet stages with a three-layer adapter and
unfreezing at epoch~20 also yields 79.0\% on LIBERO-Plus.
This variant gains 6.0 points on Spatial and loses 6.5 on
LIBERO-10 relative to standard Roll-JEPA.

\paragraph{Augmentation improves robustness to appearance changes.}
At epoch~44, independent augmentation raises LIBERO-Plus success
from 79.0\% to 83.2\%. Background and lighting changes account
for 366 of the 420 additional successes. By epoch~48, the
augmented policy records 290 more successes, reaching 86.1\%.

On the 5{,}293 trials that vary the initial robot state, object
layout, lighting, or background, success rises from 51.3\% without
future prediction to 62.2\% with it. Augmentation raises this to
70.2\% at epoch~44 and 73.6\% at epoch~48.

\RJpreviewbreak
\subsection{Sensitivity to Control-Irrelevant Visual Perturbations}
\label{sec:rj_visual_robustness}

Does the encoder discard visual variation that leaves the correct
action unchanged? We restore 48 simulator states from eight LIBERO
tasks and vary only the rendering. Each pair shares the same
physical state, proprioception, and expert actions.
We compare the two unaugmented epoch~44 policies trained with
and without future prediction.

For a clean embedding $z$ and its perturbed counterpart $z'$,
we measure representation drift as $\lVert z'-z\rVert_2/\lVert z\rVert_2$.
Action drift is the mean absolute change in the predicted action
chunk. We also measure $\Delta\mathrm{GT}$, the increase in mean
absolute error against the expert chunk relative to each policy's
clean input. Both action metrics use all 16 steps in normalized
action coordinates.

\begin{figure}[!htbp]
    \centering
    \includegraphics[width=\linewidth]{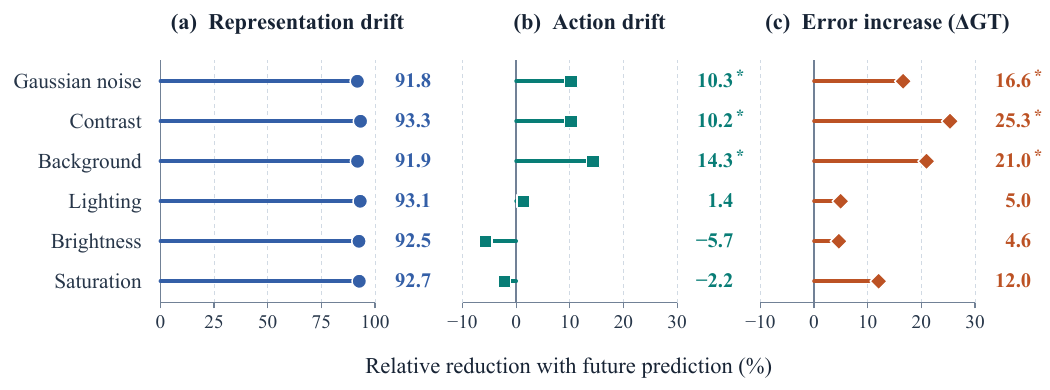}
    \caption{
    \textbf{Sensitivity to visual perturbations.}
    Relative reductions in representation drift,
    action drift, and perturbation-induced imitation
    error ($\Delta\mathrm{GT}$) with future prediction.
    Positive values indicate improved robustness.
    Asterisks indicate that 95\% paired bootstrap
    confidence intervals exclude zero.
    }
    \label{fig:rj_perturbations}
\end{figure}

\paragraph{Stable features and accurate actions.}
Future prediction reduces representation drift by
91.8--93.3\% across all six perturbations
(Fig.~\ref{fig:rj_perturbations}).
Action drift decreases for four perturbations and increases
slightly for brightness and saturation. Yet the increase in
imitation error is smaller for all six. These metrics capture
different properties of the policy. Drift measures agreement
with its own clean prediction, whereas $\Delta\mathrm{GT}$
measures the change in agreement with the expert.

\begin{figure}[!htbp]
    \centering
    \includegraphics[width=\linewidth]{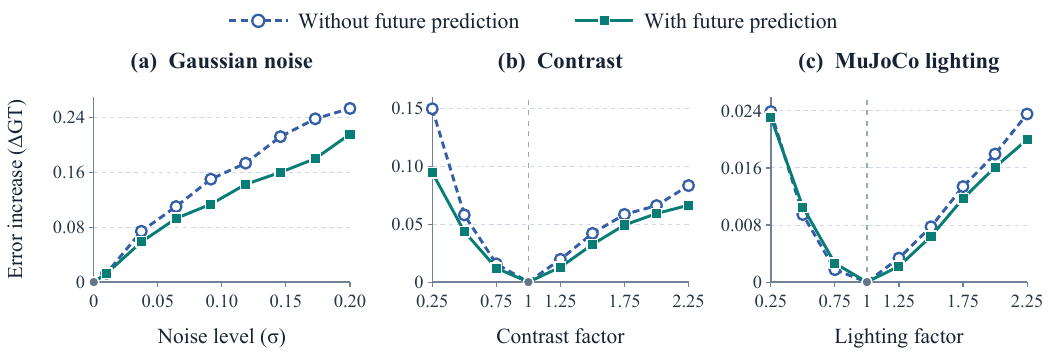}
    \caption{
    \textbf{Action robustness across perturbation intensities.}
    We report the increase in imitation error ($\Delta$GT)
    relative to each policy's unperturbed baseline.
    Each point averages 48 matched states.
    Lower values indicate greater robustness.
    }
    \label{fig:rj_intensities}
\end{figure}

\paragraph{Robustness across intensities.}
Future prediction reduces $\Delta\mathrm{GT}$ by 16.6\% under
Gaussian noise, 25.3\% under contrast changes, and 21.0\% under
background changes. For these three perturbations, paired
bootstrap confidence intervals exclude zero. The advantage
persists at all eight tested noise levels and all eight
contrast levels
(Fig.~\ref{fig:rj_intensities}).
Background changes also reverse the ranking of the two policies.
Roll-JEPA has higher imitation error on clean inputs
(0.0325 vs.\ 0.0262) but lower error on new backgrounds
(0.1331 vs.\ 0.1535).
A lower error on the original demonstrations can therefore mask
greater sensitivity to appearance changes.

\RJpreviewbreak
\subsection{Representation Compactness and Control}
\label{sec:rj_compactness}

\paragraph{Measuring compactness.}
Given the singular values $s_i$ of a matrix $M$, we compute
its effective rank~\citep{roy2007effective} as
\[
r_{\mathrm{eff}}(M)
 = \exp\!\left(-\sum_{i:p_i>0}p_i\log p_i\right),
\qquad p_i=\frac{s_i}{\sum_j s_j}.
\]
For the loss weight sweep, we apply this measure to the matrix
of 384-dimensional features, with one row per observation.
We also report $D_{90}$ to track how many principal components
explain 90\% of the variance.

\begin{figure}[!htbp]
    \centering
    \includegraphics[width=.90\linewidth]
    {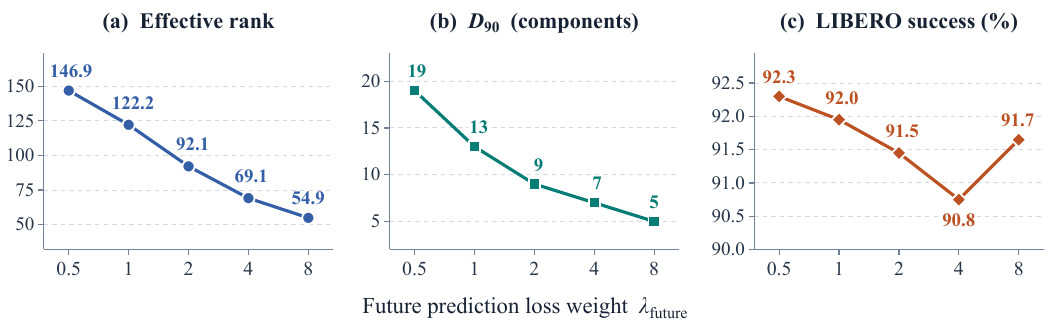}
    \caption{
    \textbf{Effect of future prediction on representation
    compactness and control performance.}
    Increasing the future prediction loss weight
    $\lambda_{\mathrm{future}}$ consistently reduces
    both the effective rank and $D_{90}$, while
    maintaining high manipulation success on LIBERO.
    $D_{90}$ denotes the minimum number of principal
    components required to explain 90\% of the
    representation variance.
    All measurements are taken at epoch 40.
    }
    \label{fig:future_weight}
\end{figure}

\paragraph{Compression without collapse.}
For each ResNet-18 trained from scratch, we extract features
from the same 20{,}480 observations, 512 per LIBERO task.
As $\lambda_{\mathrm{future}}$ increases from 0.5 to 8,
effective rank falls from 146.9 to 54.9 and $D_{90}$ from 19 to 5
(Fig.~\ref{fig:future_weight}).
Success changes from 92.3\% to 91.7\% across these endpoints.
Between weights 4 and 8, the spectrum concentrates further
even as success rises from 90.8\% to 91.7\%.
The compression is implicit. Training concentrates variance in
fewer directions while the policy continues to use the full
384-dimensional token for control.

\begin{figure}[!htbp]
    \centering
    \includegraphics[width=.91\linewidth]
    {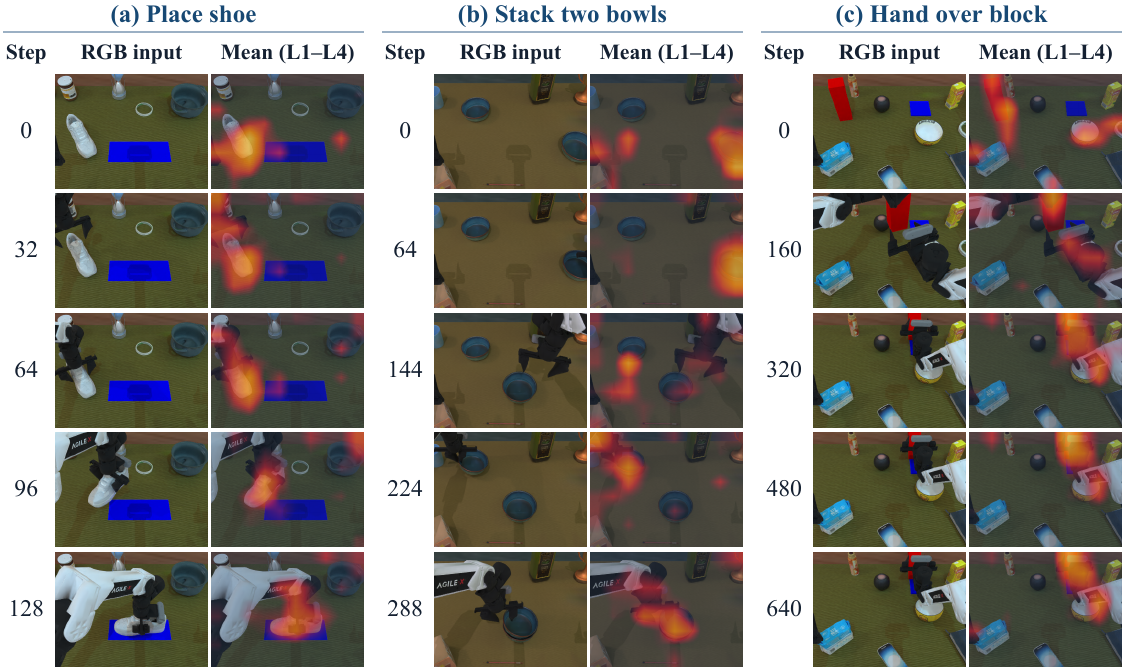}
    \caption{
    \textbf{Visualization of control-relevant regions
    on RoboTwin 2.0.}
    Each task shows RGB observations and
    attention maps averaged across the first four
    layers at selected time steps.
    }
    \label{fig:robotwin_attention}
\end{figure}

\paragraph{Where does the policy attend?}
On RoboTwin~2.0, attention follows the shoe as the gripper
moves it and shifts between bowls during stacking
(Fig.~\ref{fig:robotwin_attention}).
During handover, attention gathers around the block and the
two grippers as they meet. Across these examples, the attended
regions change with the interaction, tracking the objects and
contact locations relevant to the next action.

\RJpreviewbreak
\subsection{Ablation of Temporally Factorized Latent Prediction}
\label{sec:roll_jepa_libero_ablation}

Does breaking a long prediction into shorter steps change what the
encoder retains? We train a vision transformer
(ViT)~\citep{dosovitskiy2021image} from scratch for each variant
and extract the 384-dimensional class token. This removes the influence of visual pretraining.
All variants assign unit weight to action supervision at $t$
and $t+h$. We fix $h=nk=16$ and set
$\lambda_{\mathrm{future}}=1$ for the predictive variants.
Direct prediction processes all 16 expert actions in one update.
The factorized variants reuse the same predictor over shorter
action blocks. They see the same final target $z_{t+h}$ and
receive no intermediate latent targets.

\begin{table}[!htbp]
\centering
\caption{
\textbf{Ablation of temporally factorized latent prediction
on LIBERO (\%).}
All variants use a ViT trained from scratch.
We report the average success rates across checkpoints
at epochs~36, 40, and~44.
}
\label{tab:roll_jepa_libero_ablation}

\small
\setlength{\tabcolsep}{5pt}
\renewcommand{\arraystretch}{1.15}

\begin{tabularx}{\linewidth}
{lc*{5}{>{\centering\arraybackslash}X}}
\toprule

& & \multicolumn{5}{c}{LIBERO} \\
\cmidrule(l){3-7}

Variant & $n \times k$
& Goal & Spatial & Object & Long & Avg. \\

\midrule

No future loss
& $4 \times 4$
& 92.1 & 93.8 & 98.7 & 70.6 & 88.8 \\

Direct prediction
& $1 \times 16$
& 94.6 & \textbf{96.5} & \textbf{99.1}
& 79.2 & 92.4 \\

\midrule

Roll-JEPA
& $2 \times 8$
& 92.7 & 95.7 & 98.9 & 80.3 & 91.9 \\

\rowcolor{oursblue}
\textbf{Roll-JEPA}
& $\mathbf{4 \times 4}$
& 94.9 & 94.5 & 99.0
& \textbf{83.5} & \textbf{93.0} \\

Roll-JEPA
& $8 \times 2$
& \textbf{95.1} & 95.3 & \textbf{99.1}
& 81.5 & 92.8 \\

\bottomrule
\end{tabularx}

\par\smallskip
\begin{minipage}{\linewidth}
\footnotesize
$n \times k$ denotes $n$ successive updates of a shared
latent predictor, each conditioned on $k$ consecutive
expert actions.
All predictive variants share a 16-step prediction
horizon and supervise only the final representation.
No future loss sets $\lambda_{\mathrm{future}}=0$
while retaining action supervision at both
observation times.
Long denotes LIBERO-10.
\end{minipage}

\end{table}

\paragraph{How broadly does future prediction help?}
Holding the $4\times4$ architecture fixed, adding the future
loss raises mean success from 88.78\% to 92.95\%
(Table~\ref{tab:roll_jepa_libero_ablation}). Success rises on
27 of 40 tasks, holds steady on seven, and falls on six. The gain is
4.17 percentage points overall (95\% paired task bootstrap
interval $[2.18,6.52]$) and 12.87 on LIBERO-10
($[5.87,21.13]$). The intervals reflect task composition
within a single run per variant.

\paragraph{What does temporal factorization add?}
Direct prediction ($1\times16$) already improves overall
success by 3.58 points over the control. Replacing it with
four updates adds 0.58 points overall ($[-0.55,1.90]$).
The gain reaches 4.27 points on LIBERO-10 ($[0.33,9.13]$),
while success on Spatial falls by 2.07 points. Two moka-pot
tasks account for 53 of the 64 net additional successes on
LIBERO-10.

\paragraph{How does future prediction change the feature spectrum?}
We center ViT tokens from a common set of 16{,}000 frames and
use the normalized eigenvalues of their covariance $C$ as entropy
weights. We compare ranks within this sweep because the ResNet-18
analysis uses singular values of the feature matrix.
Mean $r_{\mathrm{eff}}(C)$
falls from 234.28 without future prediction to 45.01 with
direct prediction and 49.85 with four updates.

\subsection{Can a Low-Dimensional Visual Representation Support Control?}
\label{sec:rj_libero_control}

At epoch~44, we freeze each policy and test it on the same
three initial states per task. At each replan we change only
the visual token, keeping the task and robot inputs intact.
These 120 trials per condition form a separate evaluation.

\paragraph{Retaining the leading principal components.}
We fit principal component analysis (PCA) per encoder on 9{,}600 frames,
project the centered 384-dimensional token onto its leading
32 principal components (PCs), and restore the mean before
applying the action head. We chose 32 PCs after inspecting
offline curves.

\begin{table}[!htbp]
\centering
\caption{\textbf{Closed-loop interventions on LIBERO.}
Success (\%) on 120 matched trials. $\Delta$ reports the change
under PCA in percentage points with a 95\% interval. The last
column reports a separate test in which we replace the 38
most sensitive channels with their means.}
\label{tab:rj_libero_interventions}
\small
\setlength{\tabcolsep}{5pt}
\renewcommand{\arraystretch}{1.12}
\begin{tabularx}{\linewidth}{@{}>{\raggedright\arraybackslash}X*{2}{>{\centering\arraybackslash}X}c>{\centering\arraybackslash}X@{}}
\toprule
Variant & Original & 32 PCs & $\Delta$ for 32 PCs & Top 38 \\
\midrule
No future loss & 85.83 & 60.83 & $-25.00\;[-35.83,-14.17]$ & 87.50 \\
$1\times16$ & 91.67 & 88.33 & $-3.33\;[-10.00,2.50]$ & 51.67 \\
$2\times8$ & 88.33 & 92.50 & $+4.17\;[-1.67,10.00]$ & 67.50 \\
\rowcolor{oursblue}
$\mathbf{4\times4}$ & 90.00 & 94.17 & $+4.17\;[-1.67,10.00]$ & 55.83 \\
$8\times2$ & 95.00 & 90.83 & $-4.17\;[-8.33,0.00]$ & 55.00 \\
\bottomrule
\end{tabularx}
\end{table}

Projection reduces successes from 103 to 73 without future
prediction. Across predictive variants, success changes by at
most 4.17 points in either direction
(Table~\ref{tab:rj_libero_interventions}). The $4\times4$
policy succeeds in 108 trials before projection and 113 after
it. Its interval includes zero.

\paragraph{Replacing channels that influence the action head.}
We rank channels by the change in predicted actions when
replacing each channel with its mean on 1{,}280 calibration
frames. Replacing the top 38 together reduces $4\times4$
success from 108 to 67 trials, compared with 110 for the
bottom 38 and 111 for one random subset. Thus, control
tolerates projection onto a low-dimensional subspace but
remains sensitive to specific coordinates
(Appendix~\ref{app:rj_libero_extra}).

\section{Conclusion}
\label{sec:conclusion}

We presented Roll-JEPA, a simple and lightweight JEPA
framework for learning compact, control-relevant
representations for robot manipulation.
Roll-JEPA consists of only a shared encoder, an action
head, and a latent predictor, all trained end-to-end
without separate target networks or explicit anti-collapse
regularization.
Temporally factorized latent prediction encourages implicit
representation compression, while action supervision
preserves distinctions essential for control.
Our theoretical analysis establishes conditions under
which action supervision makes representation collapse
suboptimal and future prediction suppresses unpredictable
visual variations.
Experiments across diverse manipulation benchmarks show
that small robot policies with only tens of millions of
parameters can achieve competitive performance by learning
compact representations of the world.
Our findings highlight representation learning as
a complementary direction to model scaling and suggest
that learning what to discard is as important as
learning what to retain.

\bibliographystyle{unsrtnat}   
\bibliography{references}

@article{williamson2023importance,
  author       = {Williamson, Brian D. and Gilbert, Peter B. and Simon, Noah R. and
                  Carone, Marco},
  title        = {{A General Framework for Inference on Algorithm-Agnostic Variable Importance}},
  journal      = {Journal of the American Statistical Association},
  volume       = {118},
  number       = {543},
  pages        = {1645--1658},
  year         = {2023}
}

@article{gneiting2011forecasts,
  author       = {Gneiting, Tilmann},
  title        = {{Making and Evaluating Point Forecasts}},
  journal      = {Journal of the American Statistical Association},
  volume       = {106},
  number       = {494},
  pages        = {746--762},
  year         = {2011}
}

@inproceedings{vonkugelgen2021content,
  author       = {von K{\"u}gelgen, Julius and Sharma, Yash and Gresele, Luigi and
                  Brendel, Wieland and Sch{\"o}lkopf, Bernhard and Besserve, Michel and
                  Locatello, Francesco},
  title        = {{Self-Supervised Learning with Data Augmentations Provably Isolates Content
                  from Style}},
  booktitle    = {Advances in Neural Information Processing Systems},
  volume       = {34},
  pages        = {16451--16467},
  year         = {2021}
}

@article{jolliffe2016pca,
  author       = {Jolliffe, Ian T. and Cadima, Jorge},
  title        = {{Principal Component Analysis: A Review and Recent Developments}},
  journal      = {Philosophical Transactions of the Royal Society A: Mathematical, Physical and
                  Engineering Sciences},
  volume       = {374},
  number       = {2065},
  pages        = {20150202},
  year         = {2016}
}

@inproceedings{roy2007effective,
  author       = {Roy, Olivier and Vetterli, Martin},
  title        = {{The Effective Rank: A Measure of Effective Dimensionality}},
  booktitle    = {15th European Signal Processing Conference (EUSIPCO)},
  pages        = {606--610},
  year         = {2007}
}

@inproceedings{liu2023libero,
  author       = {Bo Liu and Yifeng Zhu and Chongkai Gao and Yihao Feng and Qiang Liu and
                  Yuke Zhu and Peter Stone},
  title        = {{LIBERO: Benchmarking Knowledge Transfer for Lifelong Robot Learning}},
  booktitle    = {Advances in Neural Information Processing Systems},
  volume       = {36},
  pages        = {44776--44791},
  year         = {2023}
}

@inproceedings{fei2026liberoplus,
  author       = {Senyu Fei and Siyin Wang and Junhao Shi and Zihao Dai and Jikun Cai and
                  Pengfang Qian and Li Ji and Xinzhe He and Shiduo Zhang and Zhaoye Fei and
                  Jinlan Fu and Jingjing Gong and Xipeng Qiu},
  title        = {{LIBERO-Plus: A Progressive Robustness Benchmark for Visual-Language-Action
                  Models}},
  booktitle    = {Proceedings of the IEEE/CVF Conference on Computer Vision and Pattern
                  Recognition},
  pages        = {38574--38583},
  year         = {2026}
}

@inproceedings{yu2020metaworld,
  author       = {Tianhe Yu and Deirdre Quillen and Zhanpeng He and Ryan Julian and
                  Karol Hausman and Chelsea Finn and Sergey Levine},
  title        = {{Meta-World: A Benchmark and Evaluation for Multi-Task and Meta Reinforcement
                  Learning}},
  booktitle    = {Proceedings of the Conference on Robot Learning},
  series       = {Proceedings of Machine Learning Research},
  volume       = {100},
  pages        = {1094--1100},
  year         = {2020}
}

@inproceedings{chen2025robotwin2,
  author       = {Tianxing Chen and Zanxin Chen and Baijun Chen and Zijian Cai and Yibin Liu and
                  Zixuan Li and Qiwei Liang and Xianliang Lin and Yiheng Ge and Zhenyu Gu and
                  Weiliang Deng and Yubin Guo and Tian Nian and Xuanbing Xie and Qiangyu Chen and
                  Kailun Su and Tianling Xu and Guodong Liu and Mengkang Hu and Huan-Ang Gao and
                  Kaixuan Wang and Zhixuan Liang and Yusen Qin and Xiaokang Yang and Ping Luo and
                  Yao Mu},
  title        = {{RoboTwin 2.0: A Scalable Data Generator and Benchmark with Strong Domain
                  Randomization for Robust Bimanual Robotic Manipulation}},
  booktitle    = {Proceedings of the 43rd International Conference on Machine Learning},
  series       = {Proceedings of Machine Learning Research},
  volume       = {306},
  pages        = {13673--13699},
  year         = {2026}
}

@article{wang2026dexjoco,
  author       = {Hanwen Wang and Weizhi Zhao and Xiangyu Wang and Siyuan Huang and He Lin and
                  Boyuan Zheng and Rongtao Xu and Gang Wang and Yao Mu and He Wang and
                  Lue Fan and Hongsheng Li and Zhaoxiang Zhang and Tieniu Tan},
  title        = {{DexJoCo: A Benchmark and Toolkit for Task-Oriented Dexterous Manipulation on
                  MuJoCo}},
  journal      = {arXiv preprint arXiv:2605.16257},
  year         = {2026}
}

@inproceedings{loshchilov2019adamw,
  author       = {Ilya Loshchilov and Frank Hutter},
  title        = {{Decoupled Weight Decay Regularization}},
  booktitle    = {International Conference on Learning Representations},
  year         = {2019}
}

@inproceedings{he2016deep,
  author       = {He, Kaiming and Zhang, Xiangyu and Ren, Shaoqing and Sun, Jian},
  title        = {{Deep Residual Learning for Image Recognition}},
  booktitle    = {Proceedings of the IEEE Conference on Computer Vision and Pattern Recognition},
  pages        = {770--778},
  year         = {2016}
}

@inproceedings{lipman2023flow,
  author    = {Lipman, Yaron and Chen, Ricky T. Q. and Ben-Hamu, Heli and Nickel, Maximilian and Le, Matt},
  title     = {Flow Matching for Generative Modeling},
  booktitle = {International Conference on Learning Representations},
  year      = {2023}
}

@inproceedings{yang2026abpolicy,
  author       = {Fan Yang and Peiguang Jing and Kaihua Qu and Ningyuan Zhao and Yuting Su},
  title        = {{ABPolicy: Asynchronous B-Spline Flow Policy for Real-Time and Smooth Robotic
                  Manipulation}},
  booktitle    = {2026 IEEE International Conference on Robotics and Automation (ICRA)},
  pages        = {21348--21355},
  year         = {2026}
}

@article{zhang2026wamrobustness,
  author       = {Zhang, Zhanguang and Li, Zhiyuan and Rahmati, Behnam and Yang, Rui Heng and
                  Ma, Yintao and Rasouli, Amir and Pakdamansavoji, Sajjad and Wu, Yangzheng and
                  Zhang, Lingfeng and Cao, Tongtong and Wen, Feng and Wang, Xinyu and
                  Quan, Xingyue and Zhang, Yingxue},
  title        = {{Do World Action Models Generalize Better than VLAs? A Robustness Study}},
  journal      = {arXiv preprint arXiv:2603.22078},
  year         = {2026}
}

@article{lee2026cotinyvla,
  author       = {Minhyeok Lee and Chiyoung Kim and Chanhoe Gu and Seongrok Kim and
                  Sanghyuk Roy Choi and Donghwan Hwang and Donghun Ryu and Seokhyun Kim},
  title        = {{CoTinyVLA: Chain-of-Thought Distillation for a Sub-Billion-Parameter
                  Vision-Language-Action Model}},
  journal      = {arXiv preprint arXiv:2607.25487},
  year         = {2026}
}

@article{lin2026holobrain,
  author       = {Xuewu Lin and Tianwei Lin and Yun Du and Hongyu Xie and Yiwei Jin and
                  Jiawei Li and Shijie Wu and Qingze Wang and Mengdi Li and Mengao Zhao and
                  Ziang Li and Chaodong Huang and Hongzhe Bi and Lichao Huang and Zhizhong Su},
  title        = {{HoloBrain-0 Technical Report}},
  journal      = {arXiv preprint arXiv:2602.12062},
  year         = {2026}
}

@article{wang2026unitas,
  author       = {Ruixiang Wang and Yongyi Su and Wenlve Zhou and Bo Yue and Hengyan Liu and
                  Dekun Lu and Yuxin Tian and Yihan Fang and Zerui Wu and Xing Hu and
                  Jietao Chen and Yong Guo and Ziyan He and Junbin Yuan and Guiliang Liu and
                  Xiaofen Xing and Kui Jia},
  title        = {{UNITAS: A 3D-Native World Action Model for Embodied Manipulation}},
  journal      = {arXiv preprint arXiv:2610.12099},
  year         = {2026}
}

@article{zhong2026evoworld,
  author       = {Zhong, Zile and Du, Yuxin and Lin, Tao and Wang, Haoxiao and Dai, Wei and
                  Zuo, Binhua and Zhao, Bo},
  title        = {{Evo-World: A Lightweight Vision-Language-Action Model with Future Motion
                  Prediction via Optical-Flow Supervision}},
  journal      = {arXiv preprint arXiv:2610.12936},
  year         = {2026}
}

@inproceedings{tang2026alam,
  author       = {Tang, Zuojin and Liu, Haoyun and Chang, Xinyuan and Wu, Changjie and
                  Huo, Dongjie and Yang, Yandan and Liu, Bin and Cai, Zhejia and Xiong, Feng and
                  Xu, Mu and Luo, Jiachen and Ma, De and Ma, Zhiheng and Pan, Gang},
  title        = {{ALAM: Algebraically Consistent Latent Action Model for Vision-Language-Action
                  Models}},
  booktitle    = {Advances in Neural Information Processing Systems},
  year         = {2026}
}

@article{rt26eff,
  author       = {Jiajun Li and Tiecheng Guo and Yifan Ye and Rongyu Zhang and Xiaowei Chi and
                  Qianpu Sun and Ying Li and Yunfan Lou and Jinqiao Wang and Zhihe Lu and
                  Meng Guo and Shanghang Zhang},
  title        = {{Efficient-WAM: A 1B-Parameter World-Action Model with Low-Cost Future
                  Imagination}},
  journal      = {arXiv preprint arXiv:2606.10040},
  year         = {2026}
}

@article{rt26dfm,
  author       = {Yitian Liu and Yuhao Wu and Weijie Shen and Zhixuan Liang and Congsheng Xu and
                  Haotian Liang and Wenjie Xu and Sheng Zhang and Zhongshan Liu and Yinan Mao and
                  Lei Xu and Xinping Guan and Ru Ying and Ran Zheng and Xiaokang Yang and
                  Wenbo Ding and Yao Mu},
  title        = {{DFM-WAM: Discrete Flow Matching World-Action Models from Pretraining to
                  Post-Training}},
  journal      = {arXiv preprint arXiv:2611.39651},
  year         = {2026}
}

@inproceedings{rt26motus,
  author       = {Hongzhe Bi and Hengkai Tan and Shenghao Xie and Zeyuan Wang and Shuhe Huang and
                  Haitian Liu and Ruowen Zhao and Yao Feng and Chendong Xiang and Yinze Rong and
                  Hongyan Zhao and Hanyu Liu and Zhizhong Su and Lei Ma and Hang Su and
                  Jun Zhu},
  title        = {{Motus: A Unified Latent Action World Model}},
  booktitle    = {Proceedings of the IEEE/CVF Conference on Computer Vision and Pattern
                  Recognition},
  pages        = {35101--35113},
  year         = {2026}
}

@inproceedings{rt26fast,
  author       = {Tianyuan Yuan and Zibin Dong and Yicheng Liu and Hang Zhao},
  title        = {{Fast-WAM: Do World Action Models Need Test-time Future Imagination?}},
  booktitle    = {Advances in Neural Information Processing Systems},
  year         = {2026}
}

@article{rt26ab,
  author       = {Yandan Yang and Shuang Zeng and Tong Lin and Xinyuan Chang and Dekang Qi and
                  Junjin Xiao and Haoyun Liu and Ronghan Chen and Yuzhi Chen and Dongjie Huo and
                  Feng Xiong and Xing Wei and Zhiheng Ma and Mu Xu},
  title        = {{ABot-M0: VLA Foundation Model for Robotic Manipulation with Action Manifold
                  Learning}},
  journal      = {arXiv preprint arXiv:2602.11236},
  year         = {2026}
}

@article{rt26turbo,
  author       = {Hengyi Xie and Chenfei Yao and Xianjin Wu and Yingying Zhu and
                  Dingkang Liang and Xiang Bai and Han Ding},
  title        = {{TurboVLA: Real-Time Vision-Language-Action Model at 32 Hz on an RTX 4090 with
                  $<1$ GB VRAM}},
  journal      = {arXiv preprint arXiv:2607.27205},
  year         = {2026}
}

@article{bai2026kiwi,
  author       = {Zeyang Bai and Kaichen Zhou and Xinhai Chang and Feng Chen and Nan Huang and
                  Mengyu Wang and Fangneng Zhan},
  title        = {{KIWI: An Adaptive Robot Policy with Key-Interval World Imagination}},
  journal      = {arXiv preprint arXiv:2612.08995},
  year         = {2026}
}

@article{zhu2026sagevla,
  author       = {Yangkun Zhu and Yifan Zhu and Chengyu Lin and Jiaqi Quan and Zilong Xie and
                  Wensi Huang and Yang Li and Minghao Liu and Jinda Du and Xingyu Ji and
                  Yao Mu and Tutian Tang and Haoxiang Ma and Junhao Cai and Dong Wei and
                  Guixing Chen and Xiaoxu Xu and Yuan Xie and Fengming Shi and Wenqiang Xu and
                  Xueyue Zhu and Yifu Yuan and Ce Hao and Jinhui Ye and Shiquan Wang and
                  Cewu Lu and Qiaojun Yu and Weinan Zhang},
  title        = {{SageVLA-D0: A Dual-System Framework for High-Frequency Interaction-Aware
                  Dexterous Manipulation}},
  journal      = {arXiv preprint arXiv:2612.02556},
  year         = {2026}
}

@article{lin2026afce,
  author       = {Min Lin and Bokai Zhou and Jianqi Lin and Kaiyuan Yang and Yicheng Chang and
                  Junjie Yu and Xiaofan Liu and Jianhua Han and Rui Li and Shen Zhao and
                  Xiaodan Liang},
  title        = {{Beyond Actions: Learning Future Operation Targets for Vision-Language-Action
                  Models}},
  journal      = {arXiv preprint arXiv:2610.13212},
  year         = {2026}
}

@inproceedings{dosovitskiy2021image,
  author       = {Dosovitskiy, Alexey and Beyer, Lucas and Kolesnikov, Alexander and
                  Weissenborn, Dirk and Zhai, Xiaohua and Unterthiner, Thomas and
                  Dehghani, Mostafa and Minderer, Matthias and Heigold, Georg and
                  Gelly, Sylvain and Uszkoreit, Jakob and Houlsby, Neil},
  title        = {{An Image is Worth $16{\times}16$ Words: Transformers for Image Recognition at
                  Scale}},
  booktitle    = {International Conference on Learning Representations},
  year         = {2021}
}

@inproceedings{zhu2024scaling,
  author       = {Minjie Zhu and Yichen Zhu and Jinming Li and Junjie Wen and Zhiyuan Xu and
                  Ning Liu and Ran Cheng and Chaomin Shen and Yaxin Peng and Feifei Feng and
                  Jian Tang},
  title        = {{Scaling Diffusion Policy in Transformer to 1 Billion Parameters for Robotic
                  Manipulation}},
  booktitle    = {2025 IEEE International Conference on Robotics and Automation (ICRA)},
  pages        = {10838--10845},
  year         = {2025}
}

@inproceedings{dehaan2019causal,
  author       = {de Haan, Pim and Jayaraman, Dinesh and Levine, Sergey},
  title        = {{Causal Confusion in Imitation Learning}},
  booktitle    = {Advances in Neural Information Processing Systems},
  volume       = {32},
  pages        = {11666--11677},
  year         = {2019}
}

@inproceedings{assran2023ijepa,
  author       = {Mahmoud Assran and Quentin Duval and Ishan Misra and Piotr Bojanowski and
                  Pascal Vincent and Michael Rabbat and Yann LeCun and Nicolas Ballas},
  title        = {{Self-Supervised Learning from Images with a Joint-Embedding Predictive
                  Architecture}},
  booktitle    = {2023 IEEE/CVF Conference on Computer Vision and Pattern Recognition (CVPR)},
  pages        = {15619--15629},
  year         = {2023}
}

@inproceedings{maes2026lewm,
  author       = {Maes, Lucas and Le Lidec, Quentin and Scieur, Damien and LeCun, Yann and
                  Balestriero, Randall},
  title        = {{LeWorldModel: Stable End-to-End Joint-Embedding Predictive Architecture from
                  Pixels}},
  booktitle    = {Advances in Neural Information Processing Systems},
  year         = {2026}
}

@article{clemente2026lajepa,
  author       = {Mateo Cl{\'e}mente and George Z. Xue and Amin Abyaneh and Liheng Ma and
                  Rui Heng Yang and Tongtong Cao and Zhanguang Zhang and Yingxue Zhang},
  title        = {{La-JEPA: Compact Robot Policies with Latent World Modeling}},
  journal      = {arXiv preprint arXiv:2611.08156},
  year         = {2026}
}

@article{xu2026jepapolicy,
  author       = {Jie Xu and Kangjin Yu and Ziyi Jin and Junjie Gao and Liqing Chen and
                  Yixian Li and Shuai Tian and Zhongpu Xia},
  title        = {{JEPA Policy: Diffusion-Free Imitation Learning via Paired Action and Future
                  Representation Prediction}},
  journal      = {arXiv preprint arXiv:2609.09630},
  year         = {2026}
}

@article{meng2026jam,
  author       = {Yanxu Meng and Yibin Yan and Ya Zhang and Weidi Xie},
  title        = {{JAM: A Joint-Embedding Predictive Action Model for Visual Robot Control}},
  journal      = {arXiv preprint arXiv:2612.10944},
  year         = {2026}
}

@inproceedings{simclr,
  author       = {Chen, Ting and Kornblith, Simon and Norouzi, Mohammad and Hinton, Geoffrey},
  title        = {{A Simple Framework for Contrastive Learning of Visual Representations}},
  booktitle    = {Proceedings of the 37th International Conference on Machine Learning},
  series       = {Proceedings of Machine Learning Research},
  volume       = {119},
  pages        = {1597--1607},
  year         = {2020}
}

@inproceedings{dino,
  author       = {Caron, Mathilde and Touvron, Hugo and Misra, Ishan and J{\'e}gou, Herv{\'e} and
                  Mairal, Julien and Bojanowski, Piotr and Joulin, Armand},
  title        = {{Emerging Properties in Self-Supervised Vision Transformers}},
  booktitle    = {Proceedings of the IEEE/CVF International Conference on Computer Vision},
  pages        = {9650--9660},
  year         = {2021}
}

@inproceedings{infomin,
  author       = {Tian, Yonglong and Sun, Chen and Poole, Ben and Krishnan, Dilip and
                  Schmid, Cordelia and Isola, Phillip},
  title        = {{What Makes for Good Views for Contrastive Learning?}},
  booktitle    = {Advances in Neural Information Processing Systems},
  volume       = {33},
  pages        = {6827--6839},
  year         = {2020}
}

@inproceedings{recon,
  author       = {Ramirez Sanchez, Robert and Heramb Nemlekar and Shahabedin Sagheb and
                  Cara M. Nunez and Dylan P. Losey},
  title        = {{RECON: Reducing Causal Confusion with Human-Placed Markers}},
  booktitle    = {2025 IEEE/RSJ International Conference on Intelligent Robots and Systems (IROS)},
  pages        = {7997--8003},
  year         = {2025}
}

@article{resolvingCausalConfusion,
  author       = {Yifei Chen and Yuzhe Zhang and Giovanni D'Urso and Nicholas Lawrance and
                  Brendan Tidd},
  title        = {{Improving Generalization Ability of Robotic Imitation Learning by Resolving
                  Causal Confusion in Observations}},
  journal      = {arXiv preprint arXiv:2507.22380},
  year         = {2025}
}

@inproceedings{copycatAgents,
  author       = {Chuan Wen and Jierui Lin and Trevor Darrell and Dinesh Jayaraman and
                  Yang Gao},
  title        = {{Fighting Copycat Agents in Behavioral Cloning from Observation Histories}},
  booktitle    = {Advances in Neural Information Processing Systems},
  volume       = {33},
  pages        = {2564--2575},
  year         = {2020}
}

@inproceedings{rad,
  author       = {Misha Laskin and Kimin Lee and Adam Stooke and Lerrel Pinto and
                  Pieter Abbeel and Aravind Srinivas},
  title        = {{Reinforcement Learning with Augmented Data}},
  booktitle    = {Advances in Neural Information Processing Systems},
  volume       = {33},
  pages        = {19884--19895},
  year         = {2020}
}

@inproceedings{soda,
  author       = {Nicklas Hansen and Xiaolong Wang},
  title        = {{Generalization in Reinforcement Learning by Soft Data Augmentation}},
  booktitle    = {2021 IEEE International Conference on Robotics and Automation (ICRA)},
  pages        = {13611--13617},
  year         = {2021}
}

@inproceedings{dbc,
  author       = {Amy Zhang and Rowan McAllister and Roberto Calandra and Yarin Gal and
                  Sergey Levine},
  title        = {{Learning Invariant Representations for Reinforcement Learning without
                  Reconstruction}},
  booktitle    = {International Conference on Learning Representations},
  year         = {2021}
}

@inproceedings{tia,
  author       = {Xiang Fu and Ge Yang and Pulkit Agrawal and Tommi Jaakkola},
  title        = {{Learning Task Informed Abstractions}},
  booktitle    = {Proceedings of the 38th International Conference on Machine Learning},
  series       = {Proceedings of Machine Learning Research},
  volume       = {139},
  pages        = {3480--3491},
  year         = {2021}
}

@inproceedings{deepVIB,
  author       = {Alexander A. Alemi and Ian Fischer and Joshua V. Dillon and Kevin Murphy},
  title        = {{Deep Variational Information Bottleneck}},
  booktitle    = {International Conference on Learning Representations},
  year         = {2017}
}

@inproceedings{taskDrivenIB,
  author       = {Vincent Pacelli and Anirudha Majumdar},
  title        = {{Learning Task-Driven Control Policies via Information Bottlenecks}},
  booktitle    = {Proceedings of Robotics: Science and Systems XVI},
  year         = {2020}
}

@article{multimodalIB,
  author       = {Bang You and Huaping Liu},
  title        = {{Multimodal Information Bottleneck for Deep Reinforcement Learning with
                  Multiple Sensors}},
  journal      = {Neural Networks},
  volume       = {176},
  pages        = {106347},
  year         = {2024}
}

@inproceedings{bcIB,
  author       = {Shuanghao Bai and Wanqi Zhou and Pengxiang Ding and Wei Zhao and
                  Donglin Wang and Badong Chen},
  title        = {{Rethinking Latent Redundancy in Behavior Cloning: An Information Bottleneck
                  Approach for Robot Manipulation}},
  booktitle    = {Proceedings of the 42nd International Conference on Machine Learning},
  series       = {Proceedings of Machine Learning Research},
  volume       = {267},
  pages        = {2560--2580},
  year         = {2025}
}

@article{minerva,
  author       = {Kohei Sendai and Tatsuya Matsushima and Yusuke Iwasawa},
  title        = {{MINERVA: How Small Can a Manipulation Policy Be and Still Solve LIBERO?}},
  journal      = {arXiv preprint arXiv:2609.03715},
  year         = {2026}
}

@inproceedings{rankMe,
  author       = {Quentin Garrido and Randall Balestriero and Laurent Najman and Yann LeCun},
  title        = {{RankMe: Assessing the Downstream Performance of Pretrained Self-Supervised
                  Representations by Their Rank}},
  booktitle    = {Proceedings of the 40th International Conference on Machine Learning},
  series       = {Proceedings of Machine Learning Research},
  volume       = {202},
  pages        = {10929--10974},
  year         = {2023}
}

@article{vjepa,
  author       = {Adrien Bardes and Quentin Garrido and Jean Ponce and Xinlei Chen and
                  Michael Rabbat and Yann LeCun and Mido Assran and Nicolas Ballas},
  title        = {{Revisiting Feature Prediction for Learning Visual Representations from Video}},
  journal      = {Transactions on Machine Learning Research},
  year         = {2024}
}

@inproceedings{dinoWM,
  author       = {Gaoyue Zhou and Hengkai Pan and Yann LeCun and Lerrel Pinto},
  title        = {{DINO-WM: World Models on Pre-trained Visual Features enable Zero-shot
                  Planning}},
  booktitle    = {Proceedings of the 42nd International Conference on Machine Learning},
  series       = {Proceedings of Machine Learning Research},
  volume       = {267},
  pages        = {79115--79135},
  year         = {2025}
}

@article{vjepa2,
  author       = {Mahmoud Assran and Adrien Bardes and David Fan and Quentin Garrido and
                  Russell Howes and Mojtaba Komeili and Matthew Muckley and Ammar Rizvi and
                  Claire Roberts and Koustuv Sinha and Artem Zholus and Sergio Arnaud and
                  Abha Gejji and Ada Martin and Francois Robert Hogan and Daniel Dugas and
                  Piotr Bojanowski and Vasil Khalidov and Patrick Labatut and Francisco Massa and
                  Marc Szafraniec and Kapil Krishnakumar and Yong Li and Xiaodong Ma and
                  Sarath Chandar and Franziska Meier and Yann LeCun and Michael Rabbat and
                  Nicolas Ballas},
  title        = {{V-JEPA 2: Self-Supervised Video Models Enable Understanding, Prediction and
                  Planning}},
  journal      = {arXiv preprint arXiv:2506.09985},
  year         = {2025}
}

@article{jepaVLA,
  author       = {Shangchen Miao and Ningya Feng and Jialong Wu and Ye Lin and Xu He and
                  Dong Li and Mingsheng Long},
  title        = {{JEPA-VLA: Video Predictive Embedding is Needed for VLA Models}},
  journal      = {arXiv preprint arXiv:2602.11832},
  year         = {2026}
}

@inproceedings{flare,
  author       = {Ruijie Zheng and Jing Wang and Scott Reed and Johan Bjorck and Yu Fang and
                  Fengyuan Hu and Joel Jang and Kaushil Kundalia and Zongyu Lin and
                  Lo{\"i}c Magne and Avnish Narayan and You Liang Tan and Guanzhi Wang and
                  Qi Wang and Jiannan Xiang and Yinzhen Xu and Seonghyeon Ye and Jan Kautz and
                  Furong Huang and Yuke Zhu and Linxi Fan},
  title        = {{FLARE: Robot Learning with Implicit World Modeling}},
  booktitle    = {Proceedings of the 9th Conference on Robot Learning},
  series       = {Proceedings of Machine Learning Research},
  volume       = {305},
  pages        = {3952--3971},
  year         = {2025}
}

@article{vlaJEPA,
  author       = {Jingwen Sun and Wenyao Zhang and Zekun Qi and Shaojie Ren and Zezhi Liu and
                  Hanxin Zhu and Guangzhong Sun and Xin Jin and Zhibo Chen},
  title        = {{VLA-JEPA: Enhancing Vision-Language-Action Model with Latent World Model}},
  journal      = {arXiv preprint arXiv:2602.10098},
  year         = {2026}
}

@article{actJEPA,
  author       = {Aleksandar Vujinovi{\'c} and Aleksandar Kova{\v{c}}evi{\'c}},
  title        = {{ACT-JEPA: Novel Joint-Embedding Predictive Architecture for Efficient Policy
                  Representation Learning}},
  journal      = {IEEE Access},
  volume       = {14},
  pages        = {78895--78906},
  year         = {2026}
}

@article{stageWAM,
  author       = {Xiao Liu and Yuguang Yang and Xi Wang and Kai Jiang and Cheng Chi and
                  Yong Xu and Wenchao Ding and Yilun Chen and Yan Wang},
  title        = {{StageWAM: Joint-Embedding Stage Prediction for World-Action Models in Robot
                  Manipulation}},
  journal      = {arXiv preprint arXiv:2608.10780},
  year         = {2026}
}

@inproceedings{byol,
  author       = {Jean-Bastien Grill and Florian Strub and Florent Altch{\'e} and
                  Corentin Tallec and Pierre H. Richemond and Elena Buchatskaya and
                  Carl Doersch and Bernardo Avila Pires and Zhaohan Daniel Guo and
                  Mohammad Gheshlaghi Azar and Bilal Piot and Koray Kavukcuoglu and
                  R{\'e}mi Munos and Michal Valko},
  title        = {{Bootstrap Your Own Latent -- A New Approach to Self-Supervised Learning}},
  booktitle    = {Advances in Neural Information Processing Systems},
  volume       = {33},
  pages        = {21271--21284},
  year         = {2020}
}

@inproceedings{simSiam,
  author       = {Xinlei Chen and Kaiming He},
  title        = {{Exploring Simple Siamese Representation Learning}},
  booktitle    = {Proceedings of the IEEE/CVF Conference on Computer Vision and Pattern
                  Recognition},
  pages        = {15750--15758},
  year         = {2021}
}

@inproceedings{vicReg,
  author       = {Adrien Bardes and Jean Ponce and Yann LeCun},
  title        = {{VICReg: Variance-Invariance-Covariance Regularization for Self-Supervised
                  Learning}},
  booktitle    = {International Conference on Learning Representations},
  year         = {2022}
}

@article{leJEPA,
  author       = {Randall Balestriero and Yann LeCun},
  title        = {{LeJEPA: Provable and Scalable Self-Supervised Learning Without the Heuristics}},
  journal      = {arXiv preprint arXiv:2511.08544},
  year         = {2025}
}

@article{deltaJEPA,
  author       = {Zhenghao Zhang and Yuanxiang Wang and Zhenyu Guan and Yujia Yang and
                  Bingkang Shi and Tianyu Zong and Hongzhu Yi and Guoqing Chao and
                  Xingchen Chen and Tiankun Yang and Chenxi Bao and Tao Yu and Jingjing Zhou and
                  Jungang Xu},
  title        = {{Delta-JEPA: Learning Action-Sensitive World Models via Latent Difference
                  Decoding}},
  journal      = {arXiv preprint arXiv:2606.31232},
  year         = {2026}
}

@article{contrastiveInverseJEPA,
  author       = {Jack Boylan and Chris Hokamp},
  title        = {{No Gaussian Required: Contrastive Inverse Dynamics for JEPA World Models}},
  journal      = {arXiv preprint arXiv:2608.17542},
  year         = {2026}
}

@article{e2eWAM,
  author       = {Junming Zhao and Shi Sheng and Jiacheng You and Chenxi Li and Bowen Hu and
                  Chengbo Yuan and Yingdong Hu and Weirui Ye and Yang Gao},
  title        = {{Elucidating the Design Space of End-to-end Latent Representation Learning in
                  World Action Models}},
  journal      = {arXiv preprint arXiv:2611.41351},
  year         = {2026}
}

@inproceedings{unipi,
  author       = {Yilun Du and Mengjiao Yang and Bo Dai and Hanjun Dai and Ofir Nachum and
                  Joshua B. Tenenbaum and Dale Schuurmans and Pieter Abbeel},
  title        = {{Learning Universal Policies via Text-Guided Video Generation}},
  booktitle    = {Advances in Neural Information Processing Systems},
  volume       = {36},
  pages        = {9156--9172},
  year         = {2023}
}

@inproceedings{susie,
  author       = {Kevin Black and Mitsuhiko Nakamoto and Pranav Atreya and Homer Walke and
                  Chelsea Finn and Aviral Kumar and Sergey Levine},
  title        = {{Zero-Shot Robotic Manipulation with Pre-Trained Image-Editing Diffusion
                  Models}},
  booktitle    = {International Conference on Learning Representations},
  year         = {2024}
}

@inproceedings{seer,
  author       = {Yang Tian and Sizhe Yang and Jia Zeng and Ping Wang and Dahua Lin and
                  Hao Dong and Jiangmiao Pang},
  title        = {{Predictive Inverse Dynamics Models are Scalable Learners for Robotic
                  Manipulation}},
  booktitle    = {International Conference on Learning Representations},
  year         = {2025}
}

@inproceedings{gr1,
  author       = {Hongtao Wu and Ya Jing and Chilam Cheang and Guangzeng Chen and Jiafeng Xu and
                  Xinghang Li and Minghuan Liu and Hang Li and Tao Kong},
  title        = {{Unleashing Large-Scale Video Generative Pre-training for Visual Robot
                  Manipulation}},
  booktitle    = {International Conference on Learning Representations},
  year         = {2024}
}

@article{gr2,
  author       = {Chi-Lam Cheang and Guangzeng Chen and Ya Jing and Tao Kong and Hang Li and
                  Yifeng Li and Yuxiao Liu and Hongtao Wu and Jiafeng Xu and Yichu Yang and
                  Hanbo Zhang and Minzhao Zhu},
  title        = {{GR-2: A Generative Video-Language-Action Model with Web-Scale Knowledge for
                  Robot Manipulation}},
  journal      = {arXiv preprint arXiv:2410.06158},
  year         = {2024}
}

@inproceedings{videoVLA,
  author       = {Yichao Shen and Fangyun Wei and Zhiying Du and Yaobo Liang and Yan Lu and
                  Jiaolong Yang and Nanning Zheng and Baining Guo},
  title        = {{VideoVLA: Video Generators Can Be Generalizable Robot Manipulators}},
  booktitle    = {Advances in Neural Information Processing Systems},
  volume       = {38},
  year         = {2025}
}

@article{dreamZero,
  author       = {Seonghyeon Ye and Yunhao Ge and Kaiyuan Zheng and Shenyuan Gao and
                  Sihyun Yu and George Kurian and Suneel Indupuru and You Liang Tan and
                  Chuning Zhu and Jiannan Xiang and Ayaan Malik and Kyungmin Lee and
                  William Liang and Nadun Ranawaka and Jiasheng Gu and Yinzhen Xu and
                  Guanzhi Wang and Fengyuan Hu and Avnish Narayan and Johan Bjorck and
                  Jing Wang and Gwanghyun Kim and Dantong Niu and Ruijie Zheng and Yuqi Xie and
                  Jimmy Wu and Qi Wang and Ryan Julian and Danfei Xu and Yilun Du and
                  Yevgen Chebotar and Scott Reed and Jan Kautz and Yuke Zhu and
                  Linxi ``Jim'' Fan and Joel Jang},
  title        = {{World Action Models are Zero-shot Policies}},
  journal      = {arXiv preprint arXiv:2602.15922},
  year         = {2026}
}

@inproceedings{uva,
  author       = {Shuang Li and Yihuai Gao and Dorsa Sadigh and Shuran Song},
  title        = {{Unified Video Action Model}},
  booktitle    = {Proceedings of Robotics: Science and Systems XXI},
  year         = {2025}
}

@inproceedings{uwm,
  author       = {Chuning Zhu and Raymond Yu and Siyuan Feng and Benjamin Burchfiel and
                  Paarth Shah and Abhishek Gupta},
  title        = {{Unified World Models: Coupling Video and Action Diffusion for Pretraining on
                  Large Robotic Datasets}},
  booktitle    = {Proceedings of Robotics: Science and Systems XXI},
  year         = {2025}
}

@inproceedings{act,
  author       = {Tony Z. Zhao and Vikash Kumar and Sergey Levine and Chelsea Finn},
  title        = {{Learning Fine-Grained Bimanual Manipulation with Low-Cost Hardware}},
  booktitle    = {Proceedings of Robotics: Science and Systems XIX},
  year         = {2023}
}

@inproceedings{openvlaOFT,
  author       = {Moo Jin Kim and Chelsea Finn and Percy Liang},
  title        = {{Fine-Tuning Vision-Language-Action Models: Optimizing Speed and Success}},
  booktitle    = {Proceedings of Robotics: Science and Systems XXI},
  year         = {2025}
}

@article{lilaWAM,
  author       = {Fan Yang and Yuting Su and Xiaobo Wang and Yuncheng You and Fugui Fan and
                  Yuting Wu and Minghui Wu and Chenxu Zhao and JiaHong Ning and Peiguang Jing},
  title        = {{LiLa-WAM: Lightweight Latent Reasoning World-Action Model for Robotic
                  Manipulation}},
  journal      = {arXiv preprint arXiv:2608.03701},
  year         = {2026}
}

@article{lewamFu,
  author       = {Minghao Fu and Tavis Siebert and Eryk Halicki and Randall Balestriero},
  title        = {{LeWAM: End-to-End World and Action Modeling with JEPAs}},
  journal      = {arXiv preprint arXiv:2610.12818},
  year         = {2026}
}

@inproceedings{pbl,
  author       = {Zhaohan Daniel Guo and Bernardo Avila Pires and Bilal Piot and
                  Jean-Bastien Grill and Florent Altch{\'e} and R{\'e}mi Munos and
                  Mohammad Gheshlaghi Azar},
  title        = {{Bootstrap Latent-Predictive Representations for Multitask Reinforcement
                  Learning}},
  booktitle    = {Proceedings of the 37th International Conference on Machine Learning},
  series       = {Proceedings of Machine Learning Research},
  volume       = {119},
  pages        = {3875--3886},
  year         = {2020}
}

@techreport{pi2026pi1,
  title       = {{$\pi_{1}$}: Action-Native Pre-Training for Long-Horizon Reasoning and Dexterous Control},
  author      = {{Physical Intelligence}},
  institution = {Physical Intelligence},
  year        = {2026}
}

@article{sharma2026caip,
  title   = {Contrastive Action-Image Pre-Training for Visuomotor Control},
  author  = {Sharma, Yuvan and Niu, Dantong and Pai, Anirudh and
             Wang, Zekai and Liu, Zhuoyang and Shi, Baifeng and
             Saravalle, Stefano and Shao, Boning and Zheng, Ruijie and
             Wang, Jing and Kallidromitis, Konstantinos and
             Kato, Yusuke and Galasso, Fabio and Zhu, Yuke and
             Xu, Danfei and Fan, Linxi Jim and Malik, Jitendra and
             Darrell, Trevor and Herzig, Roei},
  journal = {arXiv preprint arXiv:2606.17256},
  year    = {2026}
}

@article{kimi2026k3,
  title   = {{Kimi K3}: Open Frontier Intelligence},
  author  = {{Kimi Team}},
  journal = {arXiv preprint arXiv:2607.24653},
  year    = {2026}
}

@article{schrittwieser2020muzero,
  title   = {Mastering {Atari}, {Go}, chess and shogi by
             planning with a learned model},
  author  = {Schrittwieser, Julian and Antonoglou, Ioannis
             and Hubert, Thomas and Simonyan, Karen
             and Sifre, Laurent and Schmitt, Simon
             and Guez, Arthur and Lockhart, Edward
             and Hassabis, Demis and Graepel, Thore
             and Lillicrap, Timothy and Silver, David},
  journal = {Nature},
  volume  = {588},
  number  = {7839},
  pages   = {604--609},
  year    = {2020}
}

@article{liao2026supermimic,
  title   = {{SuperMimic}: Scaling Humanoid Whole-Body
             Control with One Differentiable World Model},
  author  = {Liao, Qiayuan and Shao, Yiyang and Long, Junfeng
             and Zakka, Kevin and Horowitz, Roberto
             and Abbeel, Pieter and Sreenath, Koushil},
  journal = {arXiv preprint arXiv:2610.28480},
  year    = {2026}
}

@article{xu2026rlt,
  title   = {{RL Token}: Bootstrapping Online {RL} with
             Vision-Language-Action Models},
  author  = {Xu, Charles and Springenberg, Jost Tobias and
             Equi, Michael and Amin, Ali and Esmail, Adnan and
             Levine, Sergey and Ke, Liyiming},
  journal = {arXiv preprint arXiv:2604.23073},
  year    = {2026}
}

@inproceedings{spr,
  author       = {Max Schwarzer and Ankesh Anand and Rishab Goel and R. Devon Hjelm and
                  Aaron Courville and Philip Bachman},
  title        = {{Data-Efficient Reinforcement Learning with Self-Predictive Representations}},
  booktitle    = {International Conference on Learning Representations},
  year         = {2021}
}

@inproceedings{efficientZero,
  author       = {Weirui Ye and Shaohuai Liu and Thanard Kurutach and Pieter Abbeel and
                  Yang Gao},
  title        = {{Mastering Atari Games with Limited Data}},
  booktitle    = {Advances in Neural Information Processing Systems},
  volume       = {34},
  pages        = {25476--25488},
  year         = {2021}
}

\newpage
\appendix

\clearpage
\section{Additional Experiments on LIBERO}
\label{app:rj_libero_extra}

\subsection{Paired comparisons across tasks}
\label{app:rj_paired}

\paragraph{Training and evaluation.}
We train one ViT-S per variant from scratch on all 40 tasks.
The encoder takes a $224\times224$ wrist image and uses
$16\times16$ patches, eight layers, eight attention heads,
and two register tokens. We concatenate the normalized 384-dimensional class token,
task embedding, and seven-dimensional end-effector pose.
The action head and predictor are three-layer MLPs with
hidden width 1{,}024. We train for 45 epochs with a batch
size of 192, a learning rate of $10^{-4}$, 400 warmup steps,
and action head dropout of 0.08. At evaluation we execute
the first nine of 16 predicted actions before replanning.

\paragraph{Paired task bootstrap.}
For each task, we average success over 50 initial states
and epochs 36, 40, and 44. We resample tasks with replacement
within each suite 10{,}000 times, keeping all initial states,
checkpoints, and variants for a sampled task together.
The 6{,}000 outcomes per variant share training trajectories
and initial states. The exploratory intervals in
Table~\ref{tab:rj_paired_tasks} measure sensitivity to task
composition. They exclude variation across training seeds
and have no correction for multiple comparisons.

\begin{table}[!htbp]
\centering
\caption{\textbf{Paired success differences in percentage points.}
Each row subtracts the indicated comparator from $4\times4$.
Brackets give 95\% task bootstrap intervals. Wins, ties, and
losses count tasks by the sign of the mean difference.}
\label{tab:rj_paired_tasks}
\small
\setlength{\tabcolsep}{5pt}
\renewcommand{\arraystretch}{1.12}
\begin{tabular*}{\linewidth}{@{\extracolsep{\fill}}lccc@{}}
\toprule
Comparator & All tasks & Wins / ties / losses & LIBERO-10 \\
\midrule
No future loss & $+4.17\;[2.18,6.52]$ & 27 / 7 / 6 & $+12.87\;[5.87,21.13]$ \\
$1\times16$ & $+0.58\;[-0.55,1.90]$ & 15 / 8 / 17 & $+4.27\;[0.33,9.13]$ \\
$2\times8$ & $+1.03\;[-0.12,2.27]$ & 15 / 11 / 14 & $+3.13\;[-0.53,7.47]$ \\
$8\times2$ & $+0.20\;[-0.87,1.28]$ & 14 / 10 / 16 & $+2.00\;[-0.67,5.07]$ \\
\bottomrule
\end{tabular*}
\end{table}

\paragraph{Sensitivity to two moka-pot tasks.}
With four updates instead of one, successes increase from
69 to 99 of 150 trials for placing two moka pots on the stove,
and from 114 to 137 for turning on the stove and placing a
moka pot on it. Excluding these tasks post hoc leaves a gain
of 11 successes in 1{,}200 trials on the remaining eight
LIBERO-10 tasks ($+0.92$ points) and a loss of 18 in 5{,}700
trials across the other 38 tasks ($-0.32$ points). On those
same 38 tasks, $4\times4$ retains an advantage of 159 successes
over training without the future loss ($+2.79$ points).

\subsection{Projection at a fixed dimension}
\label{app:rj_projection}

For each encoder, we use 30 demonstrations per task and eight
frames per demonstration to estimate a mean $\mu$ and the
leading 32 eigenvectors $U_{32}$ of the feature covariance.
At every replan, the action head receives
\[
    \widetilde z = \mu + U_{32}U_{32}^{\top}(z-\mu).
\]
We intervene after the final layer normalization and before
concatenating the task and robot inputs. The 384-dimensional
interface stays fixed. We use initial states 0, 1, and 2 of
each task for all closed-loop conditions at epoch~44.

\paragraph{How much variation remains?}
On the probe test frames, the retained fraction of centered
feature energy is
$\sum_j\|\widetilde z_j-\mu\|_2^2/\sum_j\|z_j-\mu\|_2^2$.
Averaged over the three checkpoints, 32 PCs retain 35.31\%
of this energy without future prediction and 77.55\% with
$4\times4$ prediction. The offline mean absolute error (MAE)
on the first nine actions increases from 0.0363 to 0.0775 and
from 0.0416 to 0.0436, respectively. Thus 32 PCs impose the same dimensional budget but
retain different fractions of variance across policies.

\subsection{Channel interventions with a frozen action head}
\label{app:rj_channels}

We use eight frames from each of the first four probe training
demonstrations per task. On these 1{,}280 frames, we rank channels
by the root mean square change in the first nine normalized
actions after replacing one channel at a time. We rank separately
for each model and rule, then modify 38 channels together in
closed loop. Each random condition uses one mask.

\begin{table}[!htbp]
\centering
\caption{\textbf{Sensitivity to channel replacement at epoch~44.}
Counts are successes out of 120 paired trials. The control omits
the future loss. The last column
gives the change for $4\times4$ relative to its unmodified policy,
in percentage points with a 95\% interval. Each intervention
starts from the original token.}
\label{tab:rj_channel_controls}
\small
\setlength{\tabcolsep}{5pt}
\renewcommand{\arraystretch}{1.12}
\begin{tabularx}{\linewidth}{@{}l*{3}{>{\centering\arraybackslash}X}c@{}}
\toprule
Ranking & Value & Control & $4\times4$ & $\Delta$ for $4\times4$ \\
\midrule
Original & --- & 103 & 108 & --- \\
Top 38 by zeroing & Zero & 111 & 4 & $-86.67\;[-91.67,-80.83]$ \\
Top 38 by zeroing & Mean & 108 & 86 & $-18.33\;[-28.33,-9.17]$ \\
\midrule
\rowcolor{oursblue}
Top 38 by mean & Mean & 105 & 67 & $-34.17\;[-45.00,-23.33]$ \\
Bottom 38 by mean & Mean & 115 & 110 & $+1.67\;[-3.33,5.83]$ \\
Random 38 & Mean & 105 & 111 & $+2.50\;[-4.17,9.17]$ \\
\bottomrule
\end{tabularx}
\end{table}

\paragraph{Why use mean replacement?}
Channel 314 of the $4\times4$ model has mean $-4.598$ and
standard deviation 0.0103. It ranks first when zeroed but
382nd when replaced by its mean. Zeroing it changes a nearly
constant offset. Restoring the means of the same 38 channels
selected by zeroing recovers 82 successes
(Table~\ref{tab:rj_channel_controls}). We therefore use
sensitivity to mean replacement in the main comparison.
The ranking depends on the choice of feature coordinates.

\subsection{What can a linear probe recover?}
\label{app:rj_probes}

We split the 50 demonstrations of each task into 30 training,
10 validation, and 10 test episodes for the probes. Each episode
contributes eight evenly spaced anchors with a valid observation
16 steps later. We fit ridge regressions to frozen visual tokens
and select the regularization coefficient for each target on
the validation split. We estimate all standardization statistics
on the training split. The probes receive no task ID or
proprioception as input. The policy saw all demonstrations
during training, so this analysis measures linear accessibility
within the demonstration set.

\paragraph{Conditioning on task and progress.}
For each task and each of eight normalized time bins, we
subtract the training means of both tokens and targets before
fitting the probes. Time provides an approximate measure of
progress. We evaluate object positions on the 20 Spatial and
Object tasks with a uniquely identifiable target. These tasks
exclude the two moka-pot examples above.

\begin{table}[!htbp]
\centering
\caption{\textbf{Linear readout after conditioning on task and progress.}
Higher test $R^2$ indicates better prediction of deviations
from the corresponding task and time-bin means.}
\label{tab:rj_conditional_probes}
\small
\setlength{\tabcolsep}{4pt}
\renewcommand{\arraystretch}{1.1}
\begin{tabular*}{\linewidth}{@{\extracolsep{\fill}}lrrr@{}}
\toprule
Target & Test frames & No future loss & $4\times4$ \\
\midrule
Change in gripper opening over 16 steps & 3{,}200 & 0.615 & 0.699 \\
First nine actions & 3{,}200 & 0.509 & 0.534 \\
End-effector position & 3{,}200 & 0.301 & 0.181 \\
Target object position & 1{,}600 & 0.292 & 0.180 \\
Object position relative to the end effector & 1{,}600 & 0.402 & 0.321 \\
\bottomrule
\end{tabular*}
\end{table}

Future prediction makes upcoming gripper motion and actions
easier to decode, while position residuals become harder to
recover (Table~\ref{tab:rj_conditional_probes}). For comparison,
without conditioning, the $R^2$ for absolute target position
rises from 0.745 to 0.834. A probe can thus recover coarse
position differences across tasks even when it is less accurate
within a task and time bin. These results concern linear
decoding. They do not establish how the policy uses each quantity.

\subsection{How does the predictor use action order?}
\label{app:rj_order}

\paragraph{Perturbing the demonstrated sequence.}
We fix the initial token $z_t$ and target $z_{t+16}$ and
reorder the 16 normalized expert actions. Let $E$ denote the
endpoint mean squared error for the original sequence,
$E_\pi$ the error after permutation $\pi$, and
$D=\operatorname{MSE}(z_t,z_{t+16})$ the error from copying
the initial token. Within each model, we measure the gain
over copying and the cost of reordering as
\[
    G=100(1-E/D), \qquad C_\pi=100(E_\pi-E)/D .
\]
For every model we reverse the entire sequence, reverse the
order of four consecutive four-action blocks while preserving
their internal order, or reverse the actions within each
block while preserving block order.

\begin{table}[!htbp]
\centering
\caption{\textbf{Sensitivity to action order.}
Gain and perturbation costs are percentages of each model's
copy error. The three costs use the same permutations across
all predictor architectures.}
\label{tab:rj_temporal_costs}
\small
\setlength{\tabcolsep}{4pt}
\renewcommand{\arraystretch}{1.12}
\begin{tabularx}{\linewidth}{@{}*{5}{>{\centering\arraybackslash}X}@{}}
\toprule
& & \multicolumn{3}{c}{Reversal cost $C_\pi$} \\
\cmidrule(l){3-5}
Updates & Gain $G$ & All actions & Block order & Within blocks \\
\midrule
$1\times16$ & 84.34 & 34.32 & 31.00 & 7.28 \\
$2\times8$ & 84.22 & 35.96 & 31.13 & 8.91 \\
\rowcolor{oursblue}
$\mathbf{4\times4}$ & 83.53 & 39.53 & 35.28 & 11.81 \\
$8\times2$ & 79.97 & 43.12 & 39.49 & 12.67 \\
\bottomrule
\end{tabularx}
\end{table}

Reversing block order costs 31.00\% of the copy error for
direct prediction and 35.28\% for four updates. The gain over
copying changes from 84.34\% to 83.53\%
(Table~\ref{tab:rj_temporal_costs}). 
Across all three permutation types, increasing the number of updates consistently raises sensitivity to action order.

\paragraph{Do predicted features induce similar actions?}
We fix the true future proprioception and task input, then
compare the frozen action head's outputs for a predicted token
and the encoded future observation. For $4\times4$, the MAE
over the first nine normalized actions is 0.0341 with the
original action sequence, 0.1718 after reversal, and 0.2269
when copying the initial token. Direct prediction yields 0.0345
with the original sequence. This offline diagnostic measures
agreement between two outputs of the same head. The deployed
policy always uses the current observation.

\begin{table}[htbp]
\centering
\caption{\textbf{Per-task success rates of Roll-JEPA on RoboTwin 2.0 (\%).}
A single policy was trained jointly on 50 tasks using 50 clean and
500 randomized demonstrations per task.
CR2C and CR2R report success in clean and randomized scenes,
respectively, for the same epoch~18 checkpoint.}
\label{tab:rj_rt_per_task}
\small
\providecolor{oursblue}{RGB}{232,243,252}
\setlength{\tabcolsep}{2.5pt}
\renewcommand{\arraystretch}{1.13}
\begin{tabularx}{\linewidth}{
@{}>{\raggedright\arraybackslash}Xrr@{\hspace{2em}}
>{\raggedright\arraybackslash}Xrr@{}}
\toprule
Task & CR2C & CR2R & Task & CR2C & CR2R \\
\cmidrule(r{1.15em}){1-3}\cmidrule(l{0.5em}){4-6}
adjust\_bottle                & 100.0 &  98.0 & place\_can\_basket            &  72.0 &  80.0 \\
beat\_block\_hammer           &  88.0 &  96.0 & place\_cans\_plasticbox       & 100.0 & 100.0 \\
blocks\_ranking\_rgb          & 100.0 &  96.0 & place\_container\_plate       & 100.0 &  98.0 \\
blocks\_ranking\_size         &  82.0 &  68.0 & place\_dual\_shoes            &  58.0 &  60.0 \\
click\_alarmclock             & 100.0 &  98.0 & place\_empty\_cup             &  96.0 & 100.0 \\
\addlinespace[3pt]
click\_bell                   & 100.0 & 100.0 & place\_fan                    &  92.0 &  86.0 \\
dump\_bin\_bigbin             &  96.0 &  94.0 & place\_mouse\_pad             &  60.0 &  66.0 \\
grab\_roller                  & 100.0 & 100.0 & place\_object\_basket         &  98.0 &  96.0 \\
handover\_block               &  92.0 &  74.0 & place\_object\_scale          &  80.0 &  74.0 \\
handover\_mic                 & 100.0 & 100.0 & place\_object\_stand          &  94.0 &  94.0 \\
\addlinespace[3pt]
hanging\_mug                  &  24.0 &  26.0 & place\_phone\_stand           &  86.0 &  76.0 \\
lift\_pot                     & 100.0 & 100.0 & place\_shoe                   &  96.0 &  98.0 \\
move\_can\_pot                &  78.0 &  80.0 & press\_stapler                &  86.0 &  84.0 \\
move\_pillbottle\_pad         &  86.0 &  84.0 & put\_bottles\_dustbin         &  88.0 &  84.0 \\
move\_playingcard\_away       &  98.0 &  96.0 & put\_object\_cabinet          &  82.0 &  74.0 \\
\addlinespace[3pt]
move\_stapler\_pad            &  82.0 &  78.0 & rotate\_qrcode                &  80.0 &  78.0 \\
open\_laptop                  &  94.0 &  98.0 & scan\_object                  &  66.0 &  72.0 \\
open\_microwave               &  86.0 &  80.0 & shake\_bottle                 &  98.0 &  96.0 \\
pick\_diverse\_bottles        &  66.0 &  46.0 & shake\_bottle\_horizontally   & 100.0 &  96.0 \\
pick\_dual\_bottles           &  96.0 &  76.0 & stack\_blocks\_three          &  96.0 & 100.0 \\
\addlinespace[3pt]
place\_a2b\_left              &  56.0 &  68.0 & stack\_blocks\_two            &  98.0 &  96.0 \\
place\_a2b\_right             &  52.0 &  42.0 & stack\_bowls\_three           &  94.0 &  82.0 \\
place\_bread\_basket          &  80.0 &  86.0 & stack\_bowls\_two             &  92.0 &  94.0 \\
place\_bread\_skillet         &  96.0 &  70.0 & stamp\_seal                   &  86.0 &  84.0 \\
place\_burger\_fries          &  92.0 &  98.0 & turn\_switch                  &  74.0 &  64.0 \\
\midrule
\rowcolor{oursblue}
\multicolumn{4}{l}{\textbf{Mean across all 50 tasks}}
& \textbf{86.3} & \textbf{83.7} \\
\bottomrule
\end{tabularx}
\end{table}

\section{Proof of Proposition~\ref{prop:rj_retention}}
\label{app:rj_retention}

\paragraph{Population risks.}
We use fully valid windows with finite second moments,
$\lambda_{\mathrm{next}}>0$, and $\lambda_{\mathrm{future}}\ge0$.
For a sequence $v$ of $j$ actions, let
$\|v\|_{\mathrm a}=\|v\|_1/(j d_a)$.
For a latent vector, let $\|z\|_{\mathrm z}=\|z\|_2/\sqrt d$.
Write $F_\psi(z_t,A_t)=u_n=\widehat z_{t+h}$ for the complete
rollout of $P_\psi$ over the $n$ action blocks, with $h=nk$.
The two risks are
\begin{align*}
\mathcal A
&=\mathbb E\!\left[
 \|\pi_\phi(z_t,c_t)-A_t\|_{\mathrm a}
 +\lambda_{\mathrm{next}}
 \|\pi_\phi(z_{t+h},c_{t+h})-A_{t+h}\|_{\mathrm a}\right],\\
\mathcal P
&=\mathbb E\|F_\psi(z_t,A_t)-z_{t+h}\|_{\mathrm z}^2 .
\end{align*}
The second action loss uses the observed future embedding $z_{t+h}$.
Thus, for a fixed encoder, $\mathcal A$ depends on $\phi$ and
$\mathcal P$ on $\psi$, with no shared parameters between the heads.

\paragraph{Retaining a direction.}
Fix an orthonormal basis. Let $\Pi_I$ project onto the directions
indexed by $I$ and set $z_s^I=\Pi_I z_s$ for $s\in\{t,t+h\}$.
The ambient dimension $d$ stays fixed.
Let $\mathcal A_I$ and $\mathcal P_I$ be the infima over $\phi$
and $\psi$, respectively, after replacing both embeddings by
their projections. The separate optimizations give
$J_I^\star=\mathcal A_I+\lambda_{\mathrm{future}}\mathcal P_I$.
For $i\in I$ and $I^-=I\setminus\{i\}$, define
\[
g_i=\mathcal A_{I^-}-\mathcal A_I,\qquad
\delta_i=\mathcal P_I-\mathcal P_{I^-}.
\]
Then
\[
J_{I^-}^\star-J_I^\star
=g_i-\lambda_{\mathrm{future}}\delta_i .
\]
The risk is lower with $i$ exactly when this difference is positive,
which proves Eq.~\eqref{eq:rj_keep}. Equality gives a tie. For $\delta_i>0$, the threshold $g_i/\delta_i$
depends on the remaining directions. This comparison uses
projections only for analysis.

\paragraph{Excluding complete collapse.}
Define $\mathcal A_{\mathrm{ctx}}$ by taking the infimum in
$\mathcal A$ over all measurable shared rules $b(c_s)$ in place
of $\pi_\phi(z_s,c_s)$. If $E_\theta$ is constant, say $z_s=z_{\mathrm{const}}$,
then $\pi_\phi(z_{\mathrm{const}},c_s)$ is such a rule. Every constant encoder
therefore has $J\ge\mathcal A\ge\mathcal A_{\mathrm{ctx}}$.
The feasible model in Eq.~\eqref{eq:rj_gap} achieves
$J<\mathcal A_{\mathrm{ctx}}$, proving strict suboptimality.
In fact, if its margin is $\gamma=\mathcal A_{\mathrm{ctx}}-J>0$,
every model within $\varepsilon<\gamma$ of the global infimum
is nonconstant. This result concerns the objective. It does not guarantee that
gradient descent reaches a global minimum. \hfill$\square$

\paragraph{What determines $g_i$ and $\delta_i$?}
For interpretation, allow unrestricted measurable heads.
Absolute and squared errors admit conditional medians and means,
respectively, as optimal predictions~\citep{gneiting2011forecasts}.
Draw $s=t$ or $t+h$ independently of the window with probabilities
proportional to $1$ and $\lambda_{\mathrm{next}}$.
The optimal shared action rule predicts a coordinatewise median
of $A_s$ given $(z_s^I,c_s)$ under this mixture.
Indeed, for a scalar conditional distribution function $G$, the
subgradient interval of expected absolute error at $v$ is
$[2G(v^-)-1,2G(v)-1]$, which contains zero at a median.
The action head can ignore $i$, so $g_i\ge0$.
A common optimal median gives $g_i=0$. A positive $g_i$ measures
predictive value on demonstrations, which may include shortcuts.

For the predictor, let $H_I=(z_t^I,A_t)$,
$y_i$ be the $i$th coordinate of $z_{t+h}$ in the chosen basis,
and $y_-=\Pi_{I^-}z_{t+h}$.
Set $M_I=\mathbb E[y_-\mid H_I]$ and
$M_{I^-}=\mathbb E[y_-\mid H_{I^-}]$.
Since $H_{I^-}$ is a function of $H_I$, the residual $y_- - M_I$
is orthogonal in expectation to $M_I-M_{I^-}$. Hence
\[
\mathbb E\|y_- - M_{I^-}\|_2^2
=\mathbb E\|y_- - M_I\|_2^2
 +\mathbb E\|M_I-M_{I^-}\|_2^2 .
\]
Subtracting the optimal squared errors gives
\begin{equation}
 d\,\delta_i =
 \underbrace{\mathbb E\operatorname{Var}(y_i\mid H_I)}
             _{\text{cost of predicting direction }i}
 -
 \underbrace{\mathbb E\|M_I-M_{I^-}\|_2^2}
             _{\text{gain on the other directions}} .
 \label{eq:rj_net_cost}
\end{equation}
Thus $\delta_i$ can be negative. For a restricted rollout, the
right-hand side includes the additional term $d(e_I-e_{I^-})$,
where $e_I$ is the excess optimal prediction risk over the
unrestricted class. Equation~\eqref{eq:rj_keep} holds for either class.

\section{Proof of Proposition~\ref{prop:rj_variance}}
\label{app:rj_nuisance}

\paragraph{Paired renderings.}
At the future endpoint, $S$ specifies the physical state, context
$c_{t+h}$, and expert action chunk $A_{t+h}$. Let $N$ vary the
rendering, so $z_{t+h}=E_\theta(o(S,N))$. Use the same window law
as in $\mathcal P$. Write $H=(z_t,A_t)$ and
$\bar z(S)=\mathbb E[z_{t+h}\mid S]$. Define
\[
 V=\mathbb E\|z_{t+h}-\mathbb E z_{t+h}\|_{\mathrm z}^2,\qquad
 V_{\mathrm{nuis}}=\mathbb E\|z_{t+h}-\bar z(S)\|_{\mathrm z}^2 .
\]
For two conditionally independent draws $N_1,N_2$ given $S$,
write $z_{t+h}^{(j)}=E_\theta(o(S,N_j))$. Expanding the square
and using conditional independence gives
\[
 V_{\mathrm{nuis}}
 =\tfrac12\mathbb E\|z_{t+h}^{(1)}-z_{t+h}^{(2)}\|_{\mathrm z}^2 .
\]

\paragraph{Unpredictable variation.}
Let $M=\mathbb E[z_{t+h}\mid S,H]$. The assumption is that for
some $0<\kappa\le1$,
\[
 \mathbb E\|z_{t+h}-M\|_{\mathrm z}^2\ge\kappa V_{\mathrm{nuis}} .
\]
Conditioning on $A_t$ allows the demonstrated actions to reveal
information about the rendering. The rollout $u_n=F_\psi(z_t,A_t)$
is a function of $H$.
Conditioning on $(S,H)$ makes the cross term between
$z_{t+h}-M$ and $M-u_n$ vanish. Therefore
\[
 \mathcal P
 =\mathbb E\|z_{t+h}-M\|_{\mathrm z}^2
  +\mathbb E\|M-u_n\|_{\mathrm z}^2
 \ge\kappa V_{\mathrm{nuis}} .
\]
If $N$ is independent of $H$ conditional on $S$, then $M=\bar z(S)$
and one may take $\kappa=1$. For instance, conditional on an unaugmented frame, a fresh
augmentation draw can be independent of the rollout inputs.
This independence need not hold for the entire rendering,
since appearance cues can persist across time.

\paragraph{Visual advantage and total variance.}
Let $\pi_\phi^{(m)}$ return the first $m$ predicted actions and let
$A_{t+h}^{(m)}$ be the corresponding expert prefix. Define
\begin{align*}
 R_\pi&=\mathbb E\|\pi_\phi^{(m)}(z_{t+h},c_{t+h})
                   -A_{t+h}^{(m)}\|_{\mathrm a},\\
 R_{\mathrm{ctx}}&=\inf_b\mathbb E\|b(c_{t+h})
                   -A_{t+h}^{(m)}\|_{\mathrm a},
 \qquad \Delta=R_{\mathrm{ctx}}-R_\pi .
\end{align*}
This advantage concerns the future action prefix only.
In Eq.~\eqref{eq:rj_gap}, the action risk covers both full chunks.
Assume for all relevant embeddings, including their mean $z_{\mathrm{avg}}$,
and fixed $c$, that
\[
 \|\pi_\phi^{(m)}(z,c)-\pi_\phi^{(m)}(\tilde z,c)\|_{\mathrm a}
 \le L\|z-\tilde z\|_{\mathrm z},\qquad L>0 .
\]
Since $b(c)=\pi_\phi^{(m)}(z_{\mathrm{avg}},c)$ with $z_{\mathrm{avg}}=\mathbb E z_{t+h}$
is a context-only rule, the triangle inequality gives
\begin{align*}
 \Delta
 &\le\mathbb E\|\pi_\phi^{(m)}(z_{\mathrm{avg}},c_{t+h})
             -\pi_\phi^{(m)}(z_{t+h},c_{t+h})\|_{\mathrm a}\\
 &\le L\,\mathbb E\|z_{t+h}-z_{\mathrm{avg}}\|_{\mathrm z}
 \le L\sqrt V .
\end{align*}
Since $\Delta>0$, we have $V\ge\Delta^2/L^2>0$.
Combining the two bounds proves Eq.~\eqref{eq:rj_variance}. \hfill$\square$

\paragraph{Action sensitivity.}
For the paired renderings, set
$\widehat A_{t+h}^{(m,j)}=\pi_\phi^{(m)}(z_{t+h}^{(j)},c_{t+h})$.
Squaring the Lipschitz inequality and averaging gives
\begin{equation}
 V_\pi:=\tfrac12\mathbb E
 \|\widehat A_{t+h}^{(m,1)}-\widehat A_{t+h}^{(m,2)}\|_{\mathrm a}^2
 \le L^2V_{\mathrm{nuis}}
 \le L^2\mathcal P/\kappa .
 \label{eq:rj_sensitivity}
\end{equation}
Here $V_\pi$ measures the discrepancy between two predictions for
the same state. This bound applies under the rendering distribution
used to compute $\mathcal P$. It does not compare task success
across arbitrary distribution shifts.

\providecommand{\rjspectralbreak}{}
\rjspectralbreak
\paragraph{Spectral concentration.}
Let $\sigma_1\ge\cdots\ge\sigma_d$ be the covariance eigenvalues
of $z_{t+h}$. Then $V=\sum_j\sigma_j/d$. For $1\le r<d$, set
\[
 q_r=\frac{\sum_{j>r}\sigma_j}{\sum_j\sigma_j},\qquad
 \epsilon_r^2=\inf_{\dim D=r}
 \mathbb E\operatorname{dist}_{\mathrm z}(\bar z(S),D)^2 ,
\]
where $D$ ranges over affine subspaces and distance uses
$\|\cdot\|_{\mathrm z}$. By the variational characterization of
principal components~\citep{jolliffe2016pca}, the minimum squared
reconstruction error of $z_{t+h}$ over these subspaces is $Vq_r$.
Indeed, the optimal offset can be chosen at the mean. In the
covariance eigenbasis, the diagonal entries of a rank-$r$
orthogonal projector lie in $[0,1]$ and sum to $r$, so the
captured variance is at most $\sum_{j\le r}\sigma_j/d$,
attained by the leading $r$ eigenvectors.

For any such $D$, let $Q_D$ project onto the orthogonal complement
of its direction space. Since $z_{t+h}-\bar z(S)$ has conditional
mean zero given $S$, the cross term vanishes and
\begin{align*}
 \mathbb E\operatorname{dist}_{\mathrm z}(z_{t+h},D)^2
 &=\mathbb E\operatorname{dist}_{\mathrm z}(\bar z(S),D)^2
 +\mathbb E\|Q_D(z_{t+h}-\bar z(S))\|_{\mathrm z}^2\\
 &\le\mathbb E\operatorname{dist}_{\mathrm z}(\bar z(S),D)^2
 +V_{\mathrm{nuis}} .
\end{align*}
Taking the infimum and applying Proposition~\ref{prop:rj_variance}
yields
\begin{equation}
 Vq_r\le\epsilon_r^2+V_{\mathrm{nuis}},\qquad
 q_r\le\frac{L^2}{\Delta^2}
       \left(\epsilon_r^2+\frac{\mathcal P}{\kappa}\right).
 \label{eq:rj_tail}
\end{equation}

\paragraph{Effective rank.}
We apply the entropy definition of effective rank~\citep{roy2007effective}
to the covariance matrix. With $p_j=\sigma_j/\sum_i\sigma_i$,
let $r_{\mathrm{eff}}=\exp(-\sum_jp_j\log p_j)$ and use $0\log0=0$.
The leading $r$ eigenvalues carry at least $r/d$ of the variance.
Thus $q_r\le b_r:=\min\{1-r/d,(\epsilon_r^2+\mathcal P/\kappa)/V\}$.
If $b_r\le0.1$, the leading $r$ components explain at least
$90\%$ of the variance, so $D_{90}\le r$.
Splitting the entropy into the leading and remaining groups gives
\[
 \log r_{\mathrm{eff}}\le
 f(q_r),\qquad f(x)=h_2(x)+(1-x)\log r+x\log(d-r),
\]
where $h_2(x)=-x\log x-(1-x)\log(1-x)$.
The conditional entropies of the two groups are at most $\log r$
and $\log(d-r)$. Since $f'(x)=\log((1-x)(d-r)/(xr))\ge0$ for
$0<x\le1-r/d$, continuity gives
\[
 r_{\mathrm{eff}}\le \exp(h_2(b_r))\,r^{1-b_r}(d-r)^{b_r}.
\]
This bound is informative when the state-conditional means admit a
good low-dimensional approximation and the unpredictable variation
is small relative to $V$. A decrease in prediction error alone
does not imply a decrease in effective rank.

\end{document}